%% file: main.tex
\documentclass[10pt,twocolumn,letterpaper]{article}

\usepackage[pagenumbers]{cvpr} %

\input{preamble}
\definecolor{cvprblue}{rgb}{0.21,0.49,0.74}
\usepackage[pagebackref,breaklinks,colorlinks,allcolors=cvprblue]{hyperref}
\usepackage{pifont}

\usepackage{makecell}
\usepackage{booktabs,multirow}
\usepackage{mathrsfs}

\def\confName{CVPR}
\def\confYear{2027}

\newcommand{\method}{\mbox{StereoViT}\xspace}
\title{\method: Stereo Vision Transformer for Robust Robot Manipulation}

\newcommand{\myparagraph}[1]{\vspace{1pt}\noindent{\bf #1}}

\author{Dingxi Zhang$^{1,2}$ \quad
Alexey Gavryushin$^{1}$ \quad
Bernt Schiele$^{2}$ \quad
Marc Pollefeys$^{1,3}$ \quad
Haofei Xu$^{1,4}$ \\[4pt]
$^1$ETH Zurich \quad $^2$Max Planck Institute for Informatics, Saarland Informatics Campus \\
$^3$Microsoft \quad $^4$KE:SAI \\[6pt]
\normalsize \url{https://kristen-z.github.io/projects/stereovit}
}

\begin{document}

\twocolumn[{%
	\renewcommand\twocolumn[1][]{#1}%
	\maketitle
    \vspace{-2em}
	\includegraphics[width=0.98\linewidth]{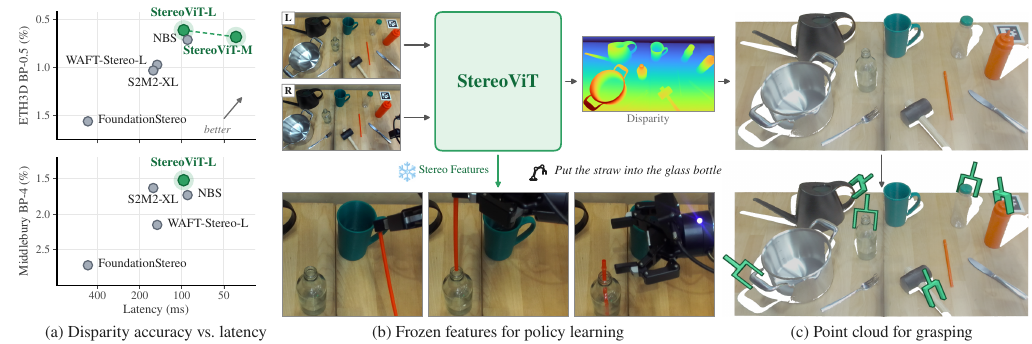}
    \captionof{figure}{\textbf{\method{} is a streamlined stereo model that is accurate, fast, and transferable to robust robot manipulation.}
(a)~Disparity accuracy vs. latency on ETH3D and Middlebury, comparing \method{} (M/L) with prior work.
(b)~From a stereo pair, \method{} predicts disparity in one forward pass, providing frozen features for policy learning (e.g., inserting a straw into a bottle).
(c)~The predicted metric point cloud captures transparent, reflective, and thin objects, enabling direct grasping via EconomicGrasp~\cite{wu2024economic}.}
	\label{fig:teaser}
    \par\medskip
}]

\input{sec/0_abstract}    
\input{sec/1_intro}

\input{sec/2_related}

\input{sec/3_method}
\input{sec/4_exp}
\input{sec/5_conclusion}

{
    \small
    \bibliographystyle{ieeenat_fullname}
    \bibliography{main}
}

\input{sec/X_suppl}

\end{document}

%% file: sec/0_abstract.tex
\begin{abstract}
Stereo cameras give robots metric geometry from passive, cheap sensors, and stereo input has been shown to improve manipulation policies over monocular RGB. Yet unlike monocular vision, stereo lacks a widely adopted feature backbone for robot learning: leading stereo models rely on cost volumes, feature warping, and iterative refinement, so their geometry emerges over many refinement steps, leaving intermediate features less suited for direct reuse. Inspired by recent evidence that these inductive biases are not strictly necessary for accuracy, we present \method, a streamlined stereo vision transformer that provides both accurate disparity and transferable stereo features for robotic manipulation. \method first uses a depth-pretrained ViT to encode each view, and then a transformer decoder to relate the stereo pair with attention, predicting disparity in a single feed-forward pass. With one checkpoint, \method ranks first on KITTI 2012 and 2015 (all metrics), ETH3D (BP-0.5), Middlebury (BP-4), and Spring (all metrics) and is 1.5–4.8× faster than most competing methods. Its depth yields the highest grasp success among stereo methods, while its frozen stereo features match the strongest diffusion policy baselines in clean scenes and achieve much higher success rates under domain randomization on the RoboTwin 2.0 benchmark. Real-world experiments further confirm these gains in unseen scenes. 
\end{abstract}
\vspace{-2em}

%% file: sec/1_intro.tex
\section{Introduction}
\label{sec:intro}

Visuomotor policies, which map camera observations directly to robot actions, have become a leading paradigm for learning manipulation from demonstrations~\cite{chi2023diffusionpolicy,zhao2023act,kim2024openvla,black2025pi0,shukor2025smolvla,bjorck2025groot,ye2026world,agarwal2026cosmos}.
Their progress relies on pretrained visual encoders, which turn raw pixels into features that support policy learning from limited demonstrations~\cite{nair2022r3m,majumdar2023vc1,shang2024theia}.
As manipulation becomes more precise and contact-rich, these features are increasingly incorporating geometric information, drawing on monocular depth estimation and multi-view reconstruction~\cite{qu2025spatialvla,yuan2025depthvla,sun2025geovla,zhao2026gem,ni2026vo}.

Stereo offers a promising yet underexplored source of geometric information for robot learning.
A pair of cameras provides metric 3D structure from a single observation, without relying on active illumination that can fail on transparent and specular surfaces~\cite{sajjan2020cleargrasp,fang2022transcg,dai2022dreds}.
Stereo also operates directly on images, allowing pretrained visual encoders to be reused~\cite{han2026stereopolicy, wen2025foundationstereo}.
Recent studies have shown that stereo observations can improve manipulation policies over monocular counterparts~\cite{han2026stereopolicy,deng2026stereovla,liu2026exstereo,hari2026eyerobot2}.

Despite these advantages, stereo foundation models~\cite{wen2025foundationstereo,guo2024stereoanything,bartolomei2025stereoanywhere} are primarily developed for disparity estimation, with less emphasis on producing general-purpose features for downstream robot learning.
Existing approaches therefore leverage stereo in different ways.
StereoVLA~\cite{deng2026stereovla} uses features from the cost volume of FoundationStereo~\cite{wen2025foundationstereo}, while StereoPolicy~\cite{han2026stereopolicy} finds that frozen FoundationStereo features underperform stereo fusion learned from task demonstrations.
Meanwhile, ExStereo~\cite{liu2026exstereo} favors explicit point clouds as input.
As these approaches also differ in their policy architectures, it remains unclear how effectively pretrained stereo features and explicit geometry can support robot manipulation under a common policy framework. 

Bridging this gap calls for a stereo backbone that provides accurate disparity while yielding transferable features that can be reused by a robot. However, leading stereo models are typically built around disparity-specific operations: cost volumes enumerate disparity hypotheses, feature warping aligns features according to current estimates, and iterative updates progressively refine the prediction~\cite{kendall2017gcnet,chang2018psmnet,lipson2021raftstereo,xu2023igev,xu2023unimatch,wang2024selective,min2025s2m2}.
Although effective for disparity estimation, these pipelines rely on successive refinement and task-specific engineering components, rather than directly producing reusable features.
Iterative refinement also adds latency, an important consideration for robotics~\cite{han2026stereopolicy,deng2026stereovla,hari2026eyerobot2}.

Recent work suggests that much of this machinery is not strictly necessary for accurate disparity estimation.
NBS~\cite{taamazyan2026nbs} and DispViT~\cite{guan2026dispvit} demonstrate the effectiveness of stereo models built on plain vision transformers \cite{dosovitskiy2021vit}. 
By removing engineered, task-specific components, such architectures offer a simpler and potentially more generalizable foundation for stereo vision.
However, accuracy gaps remain relative to specialized
stereo methods on benchmarks such as Middlebury~\cite{scharstein2014middlebury}, and whether their learned features can effectively transfer to robotics remains largely unexplored.
Inspired by these advances, we present \method, a streamlined stereo vision transformer that achieves leading disparity accuracy across five benchmarks using one checkpoint and provides transferable stereo features for robust robotic manipulation.

Specifically, \method uses a shared ViT initialized from Depth Anything~V2~\cite{yang2024dav2} to encode each view, providing depth-aware features where stereo correspondence is ambiguous.
A transformer decoder adapted from FreeFlow~\cite{bargatin2026freeflow} relates the views through window, shifted-window~\cite{liu2021swin}, and global attention.
In the global pass, cross-attention is restricted to epipolar rows on a pooled token grid, focusing interaction where correspondences lie.
A lightweight head predicts disparity as an expectation over disparity anchors, while the decoder features are kept frozen for downstream policy learning.

With a single checkpoint, \method{} ranks first on five major stereo benchmarks: KITTI 2012~\cite{geiger2012kitti}, KITTI 2015~\cite{menze2015kitti}, ETH3D (BP-0.5)~\cite{schops2017eth3d}, Middlebury (BP-4)~\cite{scharstein2014middlebury}, and Spring~\cite{mehl2023spring}.
\method{}-L runs 1.5--4.8$\times$ faster than most competing high-accuracy methods, while \method{}-M is 11$\times$ faster than FoundationStereo.
Beyond disparity estimation, its depth yields the highest grasp success among stereo methods on DREDS~\cite{dai2022dreds}, particularly for transparent objects.
Its frozen stereo features match the strongest baselines in clean RoboTwin 2.0~\cite{chen2025robotwin} scenes and achieve 1.7$\times$ the success rate of the next best method under domain randomization.
Real-world experiments further demonstrate its applicability to robust manipulation.

In summary, our contributions are:
\begin{itemize}
    \item \textbf{A streamlined stereo vision transformer.}
    \method{} predicts disparity in a single pass, eliminating cost volumes, feature warping, and iterative refinement.

    \item \textbf{State-of-the-art accuracy and efficiency.}
    A single checkpoint tops five stereo benchmarks while running 1.5--4.8$\times$ faster than most competing methods.

    \item \textbf{Transferable features for robotic manipulation.}
    \method{} improves depth-based grasping while its frozen features enable robust policy learning under visual variations in simulation and real-world experiments.
\end{itemize}

%% file: sec/2_related.tex
\section{Related Work}
\label{sec:related}

\myparagraph{Stereo disparity estimation.}
Classical stereo aggregates correspondence costs under smoothness constraints~\cite{hirschmuller2008sgm}.
Learning-based methods progress from direct disparity regression~\cite{mayer2016sceneflow} to cost volumes filtered by 3D convolutions~\cite{kendall2017gcnet,chang2018psmnet,guo2019gwcnet,shen2021cfnet,xu2020aanet}.
RAFT-Stereo~\cite{lipson2021raftstereo} introduces recurrent updates over correlation volumes, a paradigm refined by subsequent methods~\cite{li2022crestereo,xu2023igev,xu2025igevpp,wang2024selective,chen2024mocha,guan2024nmrf}.
Recent approaches improve generalization by incorporating monocular depth priors~\cite{wen2025foundationstereo,jiang2025defom,cheng2025monster,bartolomei2025stereoanywhere,guan2025bridgedepth} and scaling training data~\cite{guo2024stereoanything,wang2026waftstereo}.
Others explore attention-based cross-view interaction~\cite{li2021sttr,guo2022cstr,xu2023unimatch,weinzaepfel2023crocov2,min2025s2m2, zhang2026megaflow} or feature warping~\cite{wang2026waftstereo}, often retaining iterative refinement.
More recently, NBS~\cite{taamazyan2026nbs} and DispViT~\cite{guan2026dispvit} demonstrate strong stereo estimation with streamlined ViTs, while GeoViT~\cite{wu2026study} explores adapting pretrained video transformers to multi-view geometry.
FreeFlow~\cite{bargatin2026freeflow} introduces a hierarchical transformer for optical flow.
Building on these advances, \method{} combines depth-pretrained per-view encoding, a cross-view decoder whose global cross-attention follows epipolar rows, and an expectation-based disparity head. 
Unlike prior streamlined stereo models evaluated primarily for disparity estimation, we further explore both explicit depth and frozen stereo features for robust robot manipulation.

\myparagraph{Depth for robotic grasping.}
Stereo disparity yields metric depth, which can be
back-projected into point clouds for 6-DoF grasp
detection~\cite{wang2021gsnet,fang2023anygrasp,
wu2024economic,murali2026graspgen,han2026graspgen, fu2025gigahands}.
Grasping performance therefore depends on the quality
of the estimated depth.
Transparent and specular objects are particularly
challenging, often causing missing or corrupted depth
measurements from active sensors
~\cite{sajjan2020cleargrasp,dai2022dreds}.
Prior work addresses these failures through depth
completion~\cite{sajjan2020cleargrasp,fang2022transcg,
shi2024asgrasp}, monocular estimation
~\cite{modest2025,trans2occ2026}, or stereo-based depth
estimation~\cite{bai2024cleardepth,wei2024d3roma,
stereoanything2026,liu2025transcene,min2025depthfocus}.
We evaluate
\method{} as a drop-in depth source on the
material-diverse DREDS benchmark~\cite{dai2022dreds},
keeping the grasp detectors fixed to isolate the
effect of stereo depth quality.

\begin{figure*}[t]
  \centering
  \includegraphics[width=\textwidth]{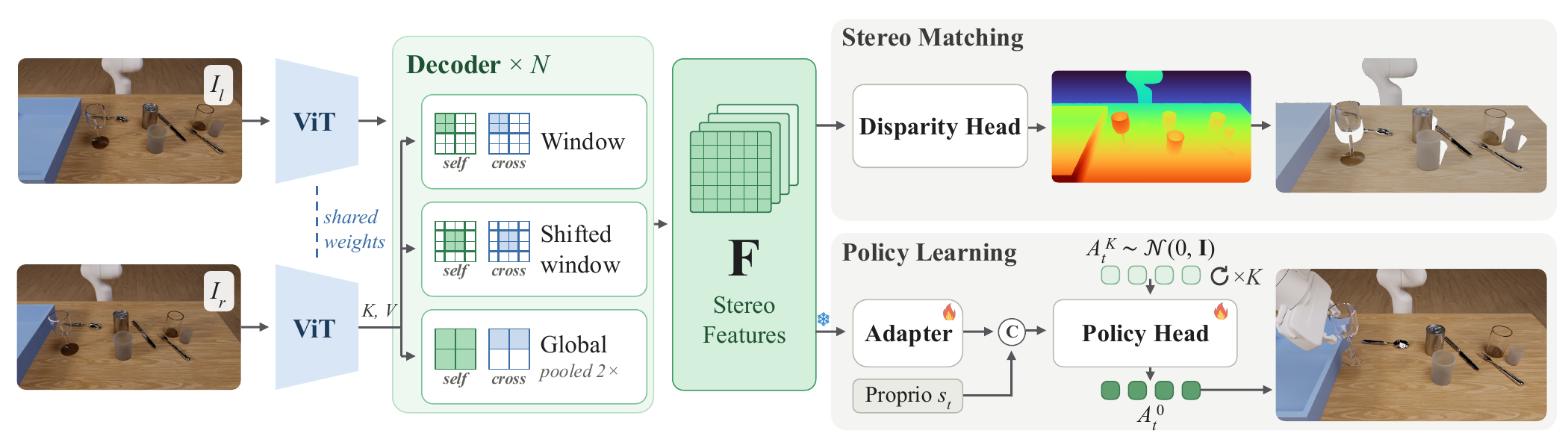}
  \caption{\textbf{Overview of \method{}.}
  A shared ViT encoder, initialized from Depth Anything V2 \cite{yang2024dav2}, embeds each view.
  A transformer decoder relates the two views through window, shifted-window and global attention, producing the stereo feature $F$ in a single forward pass.
  A light head reads disparity from $F$, and the same $F$ conditions a diffusion policy for manipulation.}
  \label{fig:pipeline}
\end{figure*}

\myparagraph{Visual representations for manipulation.}
Complementing depth-based grasp detection, pretrained visual features enable robot policies to learn from limited demonstrations~\cite{nair2022r3m,majumdar2023vc1,shang2024theia}.
Vision-language-action models inherit semantic priors from vision-language models~\cite{kim2024openvla,black2025pi0,black2025pi05,bjorck2025groot,shukor2025smolvla}, while world-action models leverage temporal priors from video generation or predictive feature learning~\cite{kim2026cosmospolicy,pai2025mimicvideo,ye2026world,agarwal2026cosmos,zhou2024dinowm,assran2025vjepa2,zheng2025flare}.
To incorporate geometric information, robot policies consume point clouds or depth-lifted image features~\cite{ze2024dp3,ze2024idp3,ke2024diffuseractor,goyal2023rvt,jia2025lift3d,yang2025fp3, jeon2026learning}, and vision-language-action models increasingly incorporate depth and 3D inputs~\cite{zhen2024_3dvla,qu2025spatialvla,li2025pointvla,yuan2025depthvla,li2025bridgevla,lin2025evo0}.
More recently, geometric foundation models~\cite{wang2025vggt,lin2025depth,wang2026pi,keetha2025mapanything} have been adopted for robot learning through feature alignment~\cite{li2025spatialforcing,sun2026rocket}, encoder replacement~\cite{abouzeid2025geoaware,qian2025gp3,ni2026vo,zhao2026gem}, point-cloud fusion~\cite{sun2025geovla}, and joint geometry-action prediction~\cite{song2026vision2geometry,xu2026actiongeometry,han2026gam}.
These models primarily target monocular or general multi-view geometry.
Stereo vision offers another source of geometric information, and recent work has demonstrated its benefits for manipulation.
StereoPolicy~\cite{han2026stereopolicy} learns stereo fusion from task demonstrations, StereoVLA~\cite{deng2026stereovla} incorporates pretrained features \cite{wen2025foundationstereo} into a VLA model, ExStereo~\cite{liu2026exstereo} uses stereo-derived point clouds, and EyeRobot~2.0~\cite{hari2026eyerobot2} combines stereo with active gaze.
While these approaches integrate stereo into different robotic pipelines, we investigate whether a stereo backbone trained for disparity estimation can provide useful features for visuomotor policies.

%% file: sec/3_method.tex
\section{Method}
\label{sec:method}
Given a rectified stereo pair $I_l, I_r \in
\mathbb{R}^{H \times W \times 3}$, \method{} estimates
the left-view disparity $d \in \mathbb{R}^{H \times W}$
in a single forward pass.
Metric depth follows as $Z = fB/d$, where $f$ is the
horizontal focal length in pixels and $B$ is the camera baseline.
The model comprises a shared image encoder $\mathcal{E}$,
a cross-view decoder $\mathcal{D}$, and a disparity head
$\mathcal{H}$ (Fig.~\ref{fig:pipeline}):
\begin{equation}
  F = \mathcal{D}\big(\mathcal{E}(I_l), \mathcal{E}(I_r)\big),
  \qquad d = \mathcal{H}(F).
  \label{eq:stereo_model}
\end{equation}
The decoder produces a $C$-channel stereo feature map
$F \in \mathbb{R}^{\frac{H}{14} \times \frac{W}{14} \times C}$,
which we use for downstream policy learning with the
stereo backbone frozen.

\subsection{Network architecture}

The encoder aggregates multi-layer pretrained image features,
the decoder integrates cross-view information through
local and global attention, and the head predicts
continuous disparity using fixed anchors.

\myparagraph{Monocular encoder.}
Cross-view evidence can be ambiguous in textureless or
occluded regions and on transparent or reflective surfaces,
where monocular cues such as shape, layout, and context
provide complementary information.
We therefore encode each view independently with a shared
ViT initialized from Depth Anything~V2
(DAv2)~\cite{yang2024dav2} and fine-tuned during stereo training.
The encoder uses its native $14 \times 14$ patch size.
Following NBS~\cite{taamazyan2026nbs}, we upsample the pretrained $37 \times 37$ positional embeddings to
$148 \times 148$ and fine-tune them.
Features from four evenly spaced encoder layers are
concatenated and linearly projected to the decoder width $C$.

\myparagraph{Cross-view decoder.}
We adopt an asymmetric decoder following
FreeFlow~\cite{bargatin2026freeflow} and
CroCo~\cite{weinzaepfel2023crocov2}.
Only the left-view tokens are updated; the right-view
tokens remain fixed and provide context for cross-attention.
To combine fine spatial detail with long-range context
efficiently, each of the $N$ blocks applies window,
shifted-window, and pooled global attention in sequence. 
Each pass consists of self-attention over the left-view
tokens, cross-attention to the right-view tokens, and an MLP:
\begin{itemize}
  \item \textbf{Window Attention.} The token grid is split into $4 \times 4$ non-overlapping windows, and attention is computed within each window, capturing local detail.
  \item \textbf{Shifted-window Attention.} The windows are shifted by half their size to exchange information across window boundaries~\cite{liu2021swin}.
  \item \textbf{Global Attention.} A stride-2 convolution downsamples both views by a factor of 2. Self-attention spans the entire left grid, while cross-attention is restricted to each token's row of the right view, the epipolar line on which its correspondence lies. A transposed convolution upsamples the result, which is added back to the tokens.
\end{itemize}

\myparagraph{Disparity head.}
In cost-volume methods, the soft argmin over disparity hypotheses is a natural readout, as each hypothesis is a matching candidate~\cite{kendall2017gcnet,wen2025foundationstereo}; without a cost volume, direct regression \cite{bargatin2026freeflow, weinzaepfel2023crocov2} could be another way. Instead, we read out the disparity as an expectation over fixed anchors, inspired by bin-based monocular
depth estimation~\cite{bhat2021adabins}.
For each decoder token, a lightweight convolutional head predicts probabilities $p_j$ over $M=128$ fixed disparity anchors $c_j = 8(j-1)$\,px, spanning 0 to 1016\,px.
The token-resolution disparity is $\widetilde d = \sum_{j=1}^{M} p_j c_j$.
The output is thus bounded and continuous between anchors, and the network only has to place probability mass rather than produce a value at pixel scale.
Convex upsampling~\cite{teed2020raft} produces the
full-resolution disparity map $d$. Compared with direct regression, this readout converges faster and reaches about half the training error at the same budget, which carries over to zero-shot accuracy (\cref{tab:ablation_stereo}).

\subsection{Training for disparity estimation}
\label{sec:method_train}

\myparagraph{Model variants.}
We train two variants with the same recipe.
\method{}-M uses a ViT-B encoder with decoder depth
$N=6$ and width $C=384$, while \method{}-L uses
a ViT-L encoder with $N=8$ and $C=512$.

\myparagraph{Supervision.}
We supervise the final full-resolution disparity using
the mixture-of-Laplace loss
$\mathscr{L}_{\mathrm{MoL}}$
~\cite{wang2024searaft,wang2026waftstereo,wang2025waft}.
The disparity head additionally predicts the mixture
parameters required by this loss.

\myparagraph{Training recipe.}
We train both variants on 4.5M synthetic stereo pairs from 12 public sources
~\cite{wen2025foundationstereo,patel2025tartanground,
wang2020tartanair,li2022crestereo,yan2025wmgstereo,
mayer2016sceneflow,tremblay2018fallingthings,cabon2020vkitti2,
tosi2021smdnets,mehl2023spring,butler2012sintel,yang2019hsm}.
We denote this mixture as SynLarge following WAFT-Stereo~\cite{wang2026waftstereo}.
The resulting checkpoints are used for zero-shot
stereo evaluation. For official benchmark submissions, we fine-tune
\method{} at higher resolution.
Following~\cite{wang2026waftstereo}, the fine-tuning
mixture combines a subset of SynLarge with the training
splits of Middlebury~\cite{scharstein2014middlebury}
and KITTI~\cite{geiger2012kitti,menze2015kitti},
together with Booster~\cite{ramirez2023booster}
and InStereo2K~\cite{bao2020instereo2k}.
The same fine-tuned checkpoint is submitted to
KITTI 2012 and 2015, Middlebury, ETH3D \cite{schops2017eth3d}, and Spring \cite{mehl2023spring}.
No ETH3D data are used for fine-tuning.

\subsection{Transfer to robotic manipulation}
\label{sec:method_policy}

We evaluate \method{} in two downstream settings:
grasp detection from predicted depth and visuomotor
policy learning from stereo features.
The stereo backbone is kept frozen in both settings.

\myparagraph{Depth-based grasp detection.}
We convert the predicted disparity to metric depth
and back-project it into a point cloud using the
camera intrinsics.
The resulting point cloud serves as input to
off-the-shelf 6-DoF grasp detectors
~\cite{wang2021gsnet,wu2024economic}.
For each detector, we keep its weights and the
downstream grasping pipeline fixed while varying
the depth source.
This evaluates the utility of the predicted geometry
without introducing a new grasping method.
Depth and grasping evaluation protocols are described
in Sec.~\ref{sec:exp_grasp}.

\myparagraph{Feature-based policy learning.}
At each time step $t$, the frozen \method{} backbone
extracts stereo features $F_t$ from the input pair.
We average-pool $F_t$ to a fixed spatial grid and
map it to a 512-dimensional observation
$z_t = g(F_t)$ using a lightweight convolutional adapter $g$.
The adapter has 1.1M parameters, an order of magnitude
fewer than the ResNet-18~\cite{he2016deep} visual encoder
(11.2M) it replaces in Diffusion Policy
(DP)~\cite{chi2023diffusionpolicy}.
We use the convolutional variant of DP to predict action
chunks of length $T_a$, conditioned on the visual features
and proprioceptive states from the last $n$ observations:
\begin{equation}
  O_t =
  \big[
    z_{t-n+1} \,\|\, s_{t-n+1}
    \,\|\, \cdots \,\|\,
    z_t \,\|\, s_t
  \big].
\end{equation}
The noise predictor $\varepsilon_\theta$ is a
1D temporal U-Net conditioned on $O_t$ and the diffusion
step $k$ through FiLM layers~\cite{perez2018film}.
During training, a ground-truth action chunk
$A_t^0 = (a_t, \ldots, a_{t+T_a-1})$ is corrupted
with Gaussian noise, and the policy learns to predict
the added noise~\cite{ho2020denoising}:
\begin{equation}
\begin{aligned}
  A_t^k &=
  \sqrt{\bar{\alpha}_k}\,A_t^0
  + \sqrt{1-\bar{\alpha}_k}\,\epsilon, \\
  \mathcal{L}_{\mathrm{DP}} &=
  \mathbb{E}_{k,\epsilon}
  \Big[
    \big\|
      \epsilon - \varepsilon_\theta(O_t,A_t^k,k)
    \big\|_2^2
  \Big],
\end{aligned}
\label{eq:policy_loss}
\end{equation}
where $\epsilon \sim \mathcal{N}(0,\mathbf{I})$,
$k \in \{1,\ldots,K\}$ is the sampled diffusion step,
and $\bar{\alpha}_k$ is determined by the noise schedule.
Only the adapter $g$ and noise predictor
$\varepsilon_\theta$ are trained.
At inference, the policy starts from
$A_t^K \sim \mathcal{N}(0,\mathbf{I})$ and denoises it
over $K$ steps to obtain an action chunk $A_t^0$.
The robot executes an initial portion of the chunk
before replanning.
More details are provided in the supplementary.

\begin{table*}[t]
\centering
\caption{\textbf{Official test benchmarks and efficiency.} Baseline metrics are sourced from official leaderboards. \method{}-L uses a single fine-tuned checkpoint across ETH3D, KITTI, Middlebury and Spring. ($^\dagger$): zero-shot evaluation on ETH3D. (--): no entry. ($^\ddagger$): re-implementation of the network. All pixels are evaluated; lower is better. Parameters, latency, and peak memory are tested on a $544{\times}960$ input using a single GH200 GPU in FP32. }
\label{tab:benchmarks}
\resizebox{\textwidth}{!}{%
\begin{tabular}{@{} l ccc ccc cc cc cc ccc @{}}
\toprule
\multirow{2}{*}{Method} & \multicolumn{3}{c}{ETH3D} & \multicolumn{3}{c}{Middlebury} & \multicolumn{2}{c}{KITTI 2012} & \multicolumn{2}{c}{KITTI 2015} & \multicolumn{2}{c}{Spring} & Params & Latency & Memory \\
\cmidrule(lr){2-4}\cmidrule(lr){5-7}\cmidrule(lr){8-9}\cmidrule(lr){10-11}\cmidrule(lr){12-13}
 & BP-0.5 & BP-2 & EPE & BP-2 & BP-4 & EPE & BP-2 & BP-3 & D1-all & D1-bg & 1px & D1 & (M) & (ms) & (GB) \\
\midrule
RAFT-Stereo~\cite{lipson2021raftstereo}    & 7.33 & 0.56 & 0.19 & 9.37 & 6.42 & 2.71 & -- & -- & 2.42 & 1.92 & 15.27 & 8.63 & 11 & 139 & 1.63 \\
UniMatch~\cite{xu2023unimatch}             & 6.44 & 0.34 & 0.21 & 11.7 & 6.07 & 1.89 & -- & -- & 1.77 & 1.49 & -- & -- & 7 & \underline{53} & 1.56 \\
CroCo-Stereo~\cite{weinzaepfel2023crocov2} & 3.51 & 0.50 & 0.15 & 11.1 & 6.75 & 2.36 & -- & -- & 1.59 & 1.38 & 7.14 & 2.71 & 437 & 1100 & 2.14 \\
Selective-IGEV~\cite{wang2024selective}    & 3.46 & 0.51 & 0.15 & 6.04 & 3.74 & 1.54 & 2.05 & 1.38 & 1.55 & 1.33 & -- & -- & 13 & 199 & \underline{1.00} \\
BridgeDepth~\cite{guan2025bridgedepth}     & 1.76 & 0.16 & 0.11 & 6.92 & 3.48 & 1.48 & 1.65 & 1.03 & 1.40 & 1.13 & -- & -- & 346 & 97 & 1.89 \\
FoundationStereo~\cite{wen2025foundationstereo}   & 1.56 & 0.26 & 0.13 & 4.26 & 2.72 & 1.24 & -- & -- & -- & -- & -- & -- & 375 & 469 & 4.68 \\
S2M2-XL~\cite{min2025s2m2}                           & 1.03 & 0.08 & 0.10 & \textbf{2.94} & \underline{1.63} & \underline{1.00} & -- & -- & -- & -- & -- & -- & 406 & 160 & 3.56 \\
WAFT-Stereo-L$^\dagger$~\cite{wang2026waftstereo}             & 0.97 & \underline{0.07} & 0.10 & 4.39 & 2.15 & 1.14 & 1.47 & 0.95 & \underline{1.28} & 1.05 & -- & -- & 380 & 150 & 2.83 \\
DispViT+ \cite{guan2026dispvit} & 2.56 & 0.29 & 0.12 & -- & -- & -- & 1.59 & 1.02 & 1.51 & 1.12 & -- & -- & 1282 & 134 & 6.25 \\
NBS~\cite{taamazyan2026nbs}$^\ddagger$                       & 0.71 & \textbf{0.04} & \underline{0.09} & 4.22 & 1.73 & 1.05 & -- & -- & -- & -- & -- & -- & 352 & 91 & 2.08 \\
\midrule
\method{}-M$^\dagger$                                & \underline{0.68} & 0.10 & \underline{0.09} & -- & -- & -- & \underline{1.30} & \underline{0.84} & 1.33 & \underline{1.00} & \underline{6.07} & \underline{2.41} & 176 & \textbf{41} & \textbf{0.96} \\
\method{}-L$^\dagger$                                & \textbf{0.64} & \textbf{0.04} & \textbf{0.08} & \underline{3.12} & \textbf{1.52} & \textbf{0.98} & \textbf{1.19} & \textbf{0.78} & \textbf{1.20} & \textbf{0.95} & \textbf{5.81} & \textbf{2.21} & 474 & 97 & 2.16 \\
\bottomrule
\end{tabular}%
}
\end{table*}

%% file: sec/4_exp.tex
\section{Experiments}
\label{sec:exp}

We evaluate \method as a disparity model in \cref{sec:exp_stereo}, as a depth source for grasping in \cref{sec:exp_grasp}, as a frozen representation for policy learning in \cref{sec:exp_policy}, and also ablate its design in \cref{sec:exp_ablation}.

\myparagraph{Implementation details.}
Both variants are trained for 200k steps with batch size
128 on $952 \times 1680$ crops.
We use AdamW~\cite{loshchilov2017decoupled} with a base
learning rate of $10^{-4}$, cosine decay, and 5\% linear
warmup; the pretrained encoder uses $0.2\times$ the
base learning rate.
Training is performed on 32 NVIDIA GH200 GPUs.
Benchmark fine-tuning uses $1456 \times 2520$ resolution,
25k steps, batch size 32, and a learning rate of
$2 \times 10^{-5}$.

\subsection{Stereo matching}
\label{sec:exp_stereo}

\myparagraph{Setup.}
For zero-shot generalization, we evaluate the synthetic-only SynLarge checkpoints on the training splits of KITTI~\cite{geiger2012kitti,menze2015kitti},
ETH3D~\cite{schops2017eth3d}, and Middlebury~\cite{scharstein2014middlebury}.
For official test-set evaluation, we use the single fine-tuned \method{}-L checkpoint described in \cref{sec:method_train}.
We report BP-$x$, the percentage of pixels with disparity error exceeding $x$ pixels; D1, the percentage with error exceeding both 3 pixels and 5\% of the ground-truth disparity; and EPE, the mean absolute
disparity error in pixels.
We also report parameter counts and measure latency and peak memory on $544 \times 960$ inputs using a single GH200 GPU in FP32.
Full benchmark results and qualitative comparisons are provided in the supplementary.

\myparagraph{Official benchmarks.}
\method{}-L achieves the best or second-best result on every metric reported in \cref{tab:benchmarks}. It improves on WAFT-Stereo-L across all reported metrics on KITTI 2012 and KITTI 2015.
On ETH3D, it achieves the lowest BP-0.5 without
fine-tuning on ETH3D.
On Middlebury, it leads on BP-4 and EPE, while S2M2-XL retains an advantage at the stricter BP-2 threshold.
On Spring, \method{}-L achieves the lowest errors on reported aggregate metrics, with \method{}-M ranking second.

\myparagraph{Efficiency.}
Crucially, these accuracy gains do not compromise efficiency and parameter count does not predict latency. 
\method{}-L is the second largest model in Tab. \ref{tab:benchmarks} yet runs in 97\,ms, on par with NBS (91 ms) and $1.5$--$4.8\times$ faster than the other high-accuracy baselines. 
Meanwhile, \method{}-M emerges as the fastest and most memory-efficient model in our comparison: at just 41\,ms and 0.96\,GB, it runs $11\times$ faster than FoundationStereo while still securing second place on ETH3D. 
By discarding cost volumes and iterative updates, \method{} breaks the traditional trade-off between speed and accuracy, improving both simultaneously.

\begin{table}[t]
\centering
\setlength{\tabcolsep}{3pt}
\caption{\textbf{Zero-shot generalization.} All methods are evaluated on the training splits on all pixels; Middlebury at quarter resolution. Lower is better.}
\label{tab:zeroshot}
\resizebox{\linewidth}{!}{%
\begin{tabular}{@{} l cc cc cc cc @{}}
\toprule
\multirow{2}{*}{Method} & \multicolumn{2}{c}{ETH3D} & \multicolumn{2}{c}{Middlebury} & \multicolumn{2}{c}{KITTI 2012} & \multicolumn{2}{c}{KITTI 2015} \\
\cmidrule(lr){2-3}\cmidrule(lr){4-5}\cmidrule(lr){6-7}\cmidrule(l){8-9}
 & BP-1 & EPE & BP-2 & EPE & D1 & EPE & D1 & EPE \\
\midrule
RAFT-Stereo~\cite{lipson2021raftstereo}           & 2.60 & 0.27 & 10.25 & 1.21 & 4.06 & 0.90 & 5.43 & 1.13 \\
UniMatch~\cite{xu2023unimatch}                    & 6.24 & 0.42 & 9.71  & 1.13 & 4.91 & 1.10 & 5.77 & 1.21 \\
Selective-IGEV~\cite{wang2024selective}           & 6.07 & 1.41 & 9.29  & 1.14 & 5.18 & 1.09 & 5.79 & 1.25 \\
BridgeDepth~\cite{guan2025bridgedepth}            & 1.25 & 0.23 & 4.30  & 0.62 & 3.33 & 0.83 & 4.52 & 1.08 \\
FoundationStereo~\cite{wen2025foundationstereo}   & 0.65 & 0.17 & 2.58  & 0.49 & \textbf{2.52} & \textbf{0.67} & \textbf{2.83} & \textbf{0.86} \\
S2M2-XL~\cite{min2025s2m2}                        & 0.58 & 0.19 & 2.74  & 0.43 & 4.06 & 0.85 & 3.09 & \underline{0.89} \\
WAFT-Stereo-L~\cite{wang2026waftstereo}           & \underline{0.53} & 0.15 & 2.22  & 0.42 & 2.83 & 0.73 & 3.08 & 0.90 \\
\midrule
\method{}-M                                       & 0.54 & \underline{0.14} & \underline{2.05}  & \underline{0.36} & \underline{2.57} & \underline{0.71} & \underline{2.97} & \underline{0.89} \\
\method{}-L                                       & \textbf{0.48} & \textbf{0.13} & \textbf{1.82}  & \textbf{0.33} & 2.61 & \underline{0.71} & 3.23 & 0.94 \\
\bottomrule
\end{tabular}%
}
\end{table}

\myparagraph{Zero-shot generalization.}
\cref{tab:zeroshot} shows that \method{}-L achieves the lowest errors on ETH3D and Middlebury among the evaluated methods, reducing Middlebury BP-2 by 18\% relative to WAFT-Stereo-L.
On KITTI, \method{}-M ranks second in D1, trailing
FoundationStereo by 0.05 and 0.14 percentage points
on KITTI 2012 and KITTI 2015, respectively.
Scaling from M to L improves performance on ETH3D
and Middlebury but not KITTI, indicating that the
benefits of increased model capacity are
dataset-dependent.

\begin{figure*}[t]
\centering
\includegraphics[width=\textwidth]{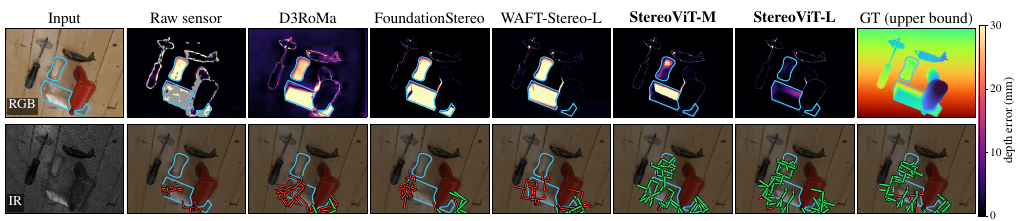}
\caption{\textbf{Qualitative depth and grasping results
on DREDS.} Each scene shows depth errors (top; 0--30\,mm;
gray: missing depth; blue outlines: transparent objects)
and EconomicGrasp \cite{wu2024economic} predictions on transparent objects (bottom; green/red: success/failure under GraspNet evaluation~\cite{fang2023graspnet}). Inputs show reference RGB and left IR images. Raw sensor denotes simulated D415 depth; GT shows ground-truth depth and grasps from its point cloud.}
\label{fig:dreds_qual}
\end{figure*}

\subsection{Robot grasping}
\label{sec:exp_grasp}

\begin{table}[t]
\centering
\small
\caption{\textbf{Depth and grasping on DREDS.} Grasps are predicted by EconomicGrasp~\cite{wu2024economic}. AP$_\mathrm{T}$ evaluates transparent objects; SR measures simulated execution success, with bootstrap standard deviations shown as subscripts.
$^\dagger$: trained on DREDS; all other stereo models are evaluated without DREDS-specific training.}
\label{tab:dreds_main}
\resizebox{\columnwidth}{!}{%
\begin{tabular}{@{} l cc ccc @{}}
\toprule
 & \multicolumn{2}{c}{Depth} & \multicolumn{3}{c}{Grasping} \\
 \cmidrule(lr){2-3} \cmidrule(l){4-6}
Method & RMSE (m)$\downarrow$ & $\delta_{1.05}$ (\%)$\uparrow$ & AP$\uparrow$ & AP$_\mathrm{T}$$\uparrow$ & SR (\%)$\uparrow$ \\
\midrule
Raw sensor                        & 0.0327 & 94.98 & 33.6 & 3.1 & 60.8$_{\pm2.9}$ \\
D3RoMa$^\dagger$~\cite{wei2024d3roma}           & 0.0155 & 95.17 & 35.9 & 10.3 & 63.1$_{\pm3.0}$ \\
FoundationStereo~\cite{wen2025foundationstereo} & 0.0160 & 96.06 & 42.3 & 10.0 & 69.2$_{\pm3.3}$ \\
WAFT-Stereo-L~\cite{wang2026waftstereo}         & 0.0125 & 96.67 & 43.4 & 14.7 & 68.9$_{\pm2.6}$ \\
\midrule
\method{}-M                              & 0.0132 & 96.30 & 43.2 & 13.8 & 66.9$_{\pm3.1}$ \\ %
\method{}-L                             & \textbf{0.0101} & \textbf{97.29} & \textbf{43.9} & \textbf{16.0} & \textbf{72.2}$_{\pm3.2}$ \\
\midrule
\textit{GT depth (upper bound)}       & -- & -- & \textit{46.3} & \textit{27.9} & \textit{75.8}$_{\pm2.9}$ \\
\bottomrule
\end{tabular}%
}
\end{table}
\myparagraph{Setup.}
We evaluate on DREDS~\cite{dai2022dreds} following D3RoMa~\cite{wei2024d3roma}, using material-randomized scenes containing diffuse, specular, and transparent objects. All stereo methods receive the same simulated RealSense D415 infrared pair.
Their predicted depth is back-projected into point clouds
and passed to a fixed EconomicGrasp detector~\cite{wu2024economic}.
All stereo models are evaluated without DREDS-specific
training except D3RoMa.
We measure depth RMSE and $\delta_{1.05}$, the fraction
of pixels within 5\% of ground truth, at $640 \times 360$
over ground-truth depths between 0.2 and 2\,m.
For grasping, we report GraspNet-1Billion
AP~\cite{fang2023graspnet} over all objects and
transparent objects only (AP$_\mathrm{T}$), assessing
collision and force closure against ground-truth meshes.
We also execute the top-ranked grasp with a simulated
Franka hand and report success rate (SR), with
uncertainty estimated by bootstrap resampling.
Ground-truth depth provides a reference for the same
grasp detector.
Further evaluation details are provided in the
supplementary.

\myparagraph{Results.}
\method{}-L achieves the best depth accuracy and the highest grasp AP and mean SR among the evaluated stereo methods (\cref{tab:dreds_main}).
Overall grasp AP differs only modestly among the strongest baselines, whereas the improvement is more pronounced on transparent objects.
Thus, aggregate grasp precision can understate the benefit of improved depth on challenging materials.
The qualitative examples in \cref{fig:dreds_qual} illustrate this distinction: missing or background-depth estimates misplace grasp contacts, while improved surface recovery supports successful grasps.
\method{}-L also outperforms the DREDS-trained D3RoMa without target-dataset training or changes to the grasp detector, demonstrating transfer to material-diverse grasping. However, transparent objects remain challenging. 

\begin{figure}[htbp]
\centering
\includegraphics[width=\linewidth]{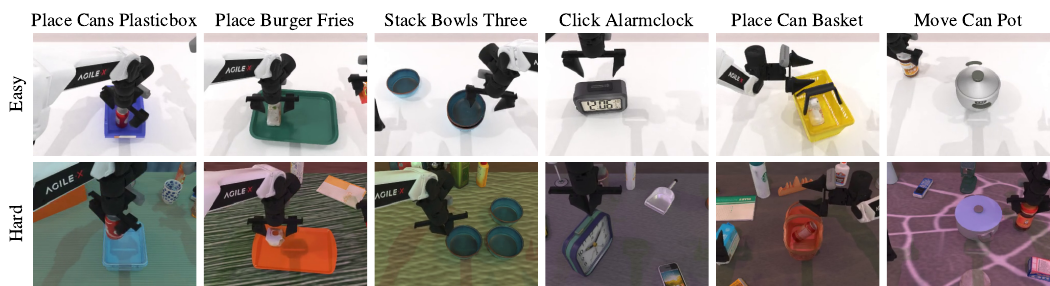}
\caption{\textbf{RoboTwin~2.0 tasks.} The six bimanual manipulation tasks used in our simulation experiments, seen from the head camera that provides the policies' visual input.}
\label{fig:robotwin_tasks}
\end{figure}

\begin{table*}[t]
\centering
\caption{\textbf{Policy learning on RoboTwin~2.0.} All methods follow a shared policy-training recipe and differ in their visual inputs and representations. We report per-task success rates (\%) in the Hard and Easy settings. The Mean columns report the average across the six tasks $\pm$ standard error, using 600 evaluation episodes per method per setting. ($^\dagger$): Ground-truth depth or point clouds. ($^*$): Our re-implementation of StereoPolicy~\cite{han2026stereopolicy}, using a frozen DINOv2 encoder and stereo fusion learned from task demonstrations.}
\label{tab:robotwin}
\setlength{\tabcolsep}{3.2pt}
\resizebox{\textwidth}{!}{%
\begin{tabular}{@{} ll cc cc cc cc cc cc cc @{}}
\toprule
\multirow{2}{*}{Method} & \multirow{2}{*}{Input}
 & \multicolumn{2}{c}{Cans Plasticbox} & \multicolumn{2}{c}{Burger Fries} & \multicolumn{2}{c}{Stack Bowls Three}
 & \multicolumn{2}{c}{Click Alarmclock} & \multicolumn{2}{c}{Can Basket} & \multicolumn{2}{c}{Move Can Pot}
 & \multicolumn{2}{c}{Mean} \\
\cmidrule(lr){3-4}\cmidrule(lr){5-6}\cmidrule(lr){7-8}\cmidrule(lr){9-10}\cmidrule(lr){11-12}\cmidrule(lr){13-14}\cmidrule(lr){15-16}
 & & Hard & Easy & Hard & Easy & Hard & Easy & Hard & Easy & Hard & Easy & Hard & Easy & Hard & Easy \\
\midrule
\multicolumn{16}{@{}l}{\textit{Encoders learned from demonstrations}} \\
DP~\cite{chi2023diffusionpolicy} & mono RGB & 0 & 40 & 0 & 72 & 0 & 63 & 5 & 61 & 0 & 18 & 0 & 39 & 0.8{\scriptsize$\pm$0.4} & 48.8{\scriptsize$\pm$1.9} \\
Stereo-DP & stereo RGB & 0 & 57 & 0 & 80 & 0 & \underline{66} & 7 & 66 & 0 & 25 & 0 & 78 & 1.2{\scriptsize$\pm$0.4} & 62.0{\scriptsize$\pm$1.8} \\
StereoPolicy$^*$~\cite{han2026stereopolicy} & stereo RGB & 29 & \textbf{92} & \underline{53} & \underline{98} & 0 & 62 & 30 & \textbf{87} & 1 & 42 & 12 & 86 & 20.8{\scriptsize$\pm$1.5} & 77.8{\scriptsize$\pm$1.5} \\
\midrule
\multicolumn{16}{@{}l}{\textit{Explicit 3D input}} \\
RGBD-DP & mono RGBD$^\dagger$ & 0 & 57 & 2 & 83 & 0 & 42 & 4 & 49 & 0 & 25 & 0 & 52 & 1.0{\scriptsize$\pm$0.4} & 51.3{\scriptsize$\pm$1.7} \\
DP3~\cite{ze2024dp3} & point cloud$^\dagger$ & 3 & 48 & 18 & 72 & 5 & 57 & 14 & 77 & 2 & 67 & 6 & 70 & 8.0{\scriptsize$\pm$1.1} & 65.2{\scriptsize$\pm$1.9} \\
\midrule
\multicolumn{16}{@{}l}{\textit{Frozen pretrained representations}} \\
DAv2-B~\cite{yang2024dav2} & mono RGB & \underline{35} & \underline{89} & 49 & \textbf{99} & \underline{7} & 65 & 18 & 76 & 1 & 66 & 7 & 73 & 19.5{\scriptsize$\pm$1.6} & 78.0{\scriptsize$\pm$1.5} \\
VGGT~\cite{wang2025vggt} & stereo RGB & 1 & 27 & 25 & 73 & 0 & 38 & 9 & 25 & 0 & 31 & 6 & 77 & 6.8{\scriptsize$\pm$1.0} & 45.2{\scriptsize$\pm$1.8} \\
FoundationStereo~\cite{wen2025foundationstereo} & stereo RGB & 13 & 78 & 18 & 83 & 1 & 49 & 12 & 69 & 0 & 62 & 1 & 78 & 7.5{\scriptsize$\pm$1.0} & 69.8{\scriptsize$\pm$1.8} \\
\method{}-M & stereo RGB & \textbf{52} & 79 & \textbf{57} & 87 & \underline{7} & \underline{66} & \textbf{48} & 79 & \textbf{15} & \textbf{75} & \underline{35} & \textbf{92} & \textbf{35.7}{\scriptsize$\pm$1.8} & \underline{79.7}{\scriptsize$\pm$1.6} \\
\method{}-L & stereo RGB & \textbf{52} & 80 & 45 & 84 & \textbf{10} & \textbf{76} & \underline{42} & \underline{86} & \underline{13} & \underline{71} & \textbf{36} & \underline{87} & \underline{33.0}{\scriptsize$\pm$1.8} & \textbf{80.7}{\scriptsize$\pm$1.6} \\
\bottomrule
\end{tabular}%
}
\end{table*}

\subsection{Policy learning}
\label{sec:exp_policy}

\subsubsection{Simulated experiments}
\myparagraph{Setup.}
We evaluate on six bimanual tasks from RoboTwin~2.0~\cite{chen2025robotwin} (Fig.~\ref{fig:robotwin_tasks}), observed by the head camera and a second rendered view with a $6$\,cm baseline that forms a rectified stereo pair.
Each policy is trained on 50 demonstrations per task in clean scenes and evaluated over 100 episodes in clean scenes (\textit{Easy}) and domain-randomized (\textit{Hard}), with distractor clutter and unseen textures and lighting.
All methods share the diffusion action model, training recipe, and demonstrations, but differ in their visual inputs and front ends.
We compare three groups:
(1) \textit{encoders learned from demonstrations}: a ResNet on monocular RGB (DP~\cite{chi2023diffusionpolicy}) or stacked stereo RGB (Stereo-DP), and StereoPolicy~\cite{han2026stereopolicy}, which learns stereo fusion on frozen DINOv2 \cite{oquab2023dinov2} features for each task;
(2) \textit{explicit 3D input}: monocular RGB with ground-truth depth (RGBD-DP) and ground-truth point clouds (DP3~\cite{ze2024dp3});
(3) \textit{frozen pretrained features} processed through our adapter:
DAv2-B~\cite{yang2024dav2} on the left view, and VGGT~\cite{wang2025vggt}, FoundationStereo~\cite{wen2025foundationstereo}, and \method{} on the stereo pair. Feature extraction follows prior work~\cite{ni2026vo,deng2026stereovla,han2026stereopolicy}.
Full configurations are provided in the supplementary.

\myparagraph{Results.}
\method{} achieves competitive clean-scene performance
while improving robustness under domain randomization,
where \method{}-M reaches $1.7\times$ the success rate
of the strongest baseline (\cref{tab:robotwin}).

\textit{Additional views and accurate geometry alone do not ensure robustness.} Stacking stereo images improves DP's Easy performance
but offers little benefit on Hard. Policies supplied with ground-truth depth or point clouds are also less robust than those using
\method{}'s frozen features.
Thus, the robustness advantage cannot be explained by additional views or depth accuracy alone.

\textit{Geometric prediction and feature transfer
are distinct capabilities.}
DAv2-B achieves comparable Easy performance but falls behind on Hard, supporting the value of the full stereo backbone beyond its monocular initialization.
The weaker transfer of VGGT and FoundationStereo further shows that geometric pretraining does not guarantee effective frozen policy features. In particular, FoundationStereo's strong disparity accuracy does not translate into comparable downstream robustness.

\textit{Pretrained stereo features improve robustness
beyond task-specific fusion.}
StereoPolicy already uses frozen pretrained image features and performs comparably in clean scenes, yet \method{}-M outperforms it on every Hard task. This supports transferring the pretrained stereo backbone rather than learning fusion from limited task demonstrations in the evaluated configurations.
Scaling from M to L brings no consistent policy gain, indicating that greater capacity alone does not ensure better transfer.

\begin{table}[t]
\centering
\small
\setlength{\tabcolsep}{4pt}
\caption{\textbf{Real-robot rollouts in out-of-distribution scenes.} Task success rate (\%) over 20 rollouts per method and task, the same 20 initial placements for every method; in parentheses the pick rate (grasping and lifting the target object). 
SP: StereoPolicy~\cite{han2026stereopolicy}; FS: FoundationStereo~\cite{wen2025foundationstereo}.}
\label{tab:real_ood}
\newcommand{\pk}[1]{{\scriptsize\color{gray}(#1)}}
\resizebox{\columnwidth}{!}{%
\begin{tabular}{@{} l ccccc @{}}
\toprule
Task & DP~\cite{chi2023diffusionpolicy} & Stereo-DP & SP & FS & \method{}-M \\
\midrule
Insert straw & 0 \pk{0}  & 0 \pk{0}  & 0 \pk{10}  & 5 \pk{15}  & \textbf{30} \pk{90} \\
Place lid    & 0 \pk{0}  & 0 \pk{0}  & 5 \pk{30}  & 20 \pk{35} & \textbf{65} \pk{80} \\
Pour glass   & 0 \pk{0}  & 0 \pk{0}  & 35 \pk{45} & 90 \pk{90} & \textbf{95} \pk{95} \\
Place riser  & 0 \pk{0}  & 0 \pk{0}  & 0 \pk{10}  & 15 \pk{30} & \textbf{40} \pk{75} \\
Hang cup     & 0 \pk{70} & 0 \pk{60} & 5 \pk{40}  & 50 \pk{95} & \textbf{75} \pk{100} \\
Stack cube   & 0 \pk{0}  & 0 \pk{5}  & 5 \pk{35}  & 25 \pk{45} & \textbf{40} \pk{65} \\
\midrule
Mean         & 0.0 \pk{11.7} & 0.0 \pk{10.8} & 8.3 \pk{28.3} & 34.2 \pk{51.7} & \textbf{57.5} \pk{84.2} \\
\bottomrule
\end{tabular}%
}
\end{table}

\begin{figure}[t]
  \centering
  \includegraphics[width=\linewidth]{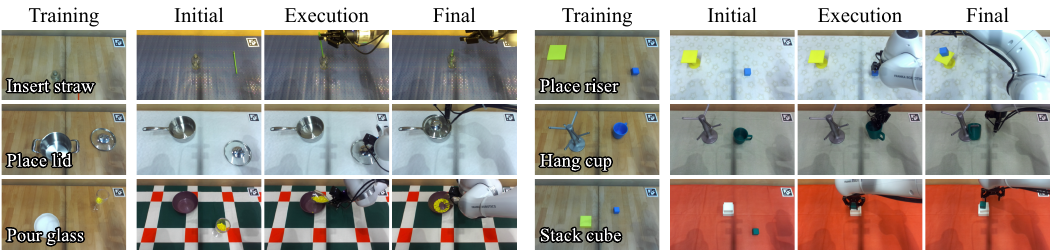}
  \caption{\textbf{Real-robot tasks.} For each of the six tasks: a training scene from the demonstrations, and a rollout of \method{} in an unseen scene (new tablecloth and object instances) at the initial state, during execution, and at the final state.}
  \label{fig:real}
\end{figure}

\begin{table*}[t]
\centering
\caption{\textbf{Ablation of stereo model design.} Each row changes one component of the full model (top). \textit{Attn.}: row (1D) or global (2D) cross-attention in the global pass. \textit{D/U}: global pass on the $2\times$ pooled grid. \textit{Head}: expectation over disparity anchors (Bins) or direct regression. \textit{Data}: our mixture (SynLarge), SceneFlow only, or the zero-shot mixture of FoundationStereo~\cite{wen2025foundationstereo} (FSD-ZS). Bad-pixel rates (\%, $\downarrow$) on all pixels, as in Tab.~\ref{tab:zeroshot}: KITTI D1, ETH3D BP-1, Middlebury-Q BP-2.}
\label{tab:ablation_stereo}
\resizebox{\textwidth}{!}{%
\begin{tabular}{@{} l cccccc c cccc @{}}
\toprule
& Enc. & Attn. & D/U & Input & Data & Head & Params (M) & KITTI-12 & KITTI-15 & ETH3D & Midd-Q \\
\midrule
Full model & DAv2-B & Row & \checkmark & $952{\times}1680$ & SynLarge & Bins & 175.6 & \textbf{2.58} & \textbf{2.99} & 1.06 & \textbf{2.69} \\
\midrule
\multirow{2}{*}{Attention}
 & DAv2-B & Global & \checkmark & $952{\times}1680$ & SynLarge & Bins & 175.6 & 2.93 & 3.22 & 1.12 & 3.32 \\
 & DAv2-B & Row & -- & $952{\times}1680$ & SynLarge & Bins & 167.9 & 2.98 & 3.30 & 1.16 & 3.46 \\
\midrule
\multirow{3}{*}{Encoder}
 & CroCo & Global & \checkmark & $952{\times}1680$ & SynLarge & Bins & 102.2 & 4.06 & 4.13 & 1.51 & 4.68 \\
 & DINOv3-B & Row & \checkmark & $952{\times}1680$ & SynLarge & Bins & 158.9 & 2.95 & 3.37 & 0.99 & 3.74 \\
 & DAv3-B & Row & \checkmark & $952{\times}1680$ & SynLarge & Bins & 176.8 & 2.96 & 3.26 & \textbf{0.97} & 3.57 \\
\midrule
\multirow{3}{*}{Data / Input}
 & DAv2-B & Row & \checkmark & $952{\times}1680$ & SceneFlow & Bins & 175.6 & 59.0 & 80.8 & 99.4 & 64.3 \\
 & DAv2-B & Row & \checkmark & $952{\times}1680$ & FSD-ZS & Bins & 175.6 & 3.65 & 3.69 & 1.72 & 3.77 \\
 & DAv2-B & Row & \checkmark & $544{\times}960$ & SynLarge & Bins & 175.6 & 2.81 & 3.32 & 1.24 & 3.29 \\
\midrule
Head & DAv2-B & Row & \checkmark & $952{\times}1680$ & SynLarge & Regr. & 175.1 & 2.91 & 3.46 & 1.42 & 3.77 \\
\bottomrule
\end{tabular}%
}
\end{table*}

\begin{table}[t]
\centering
\small
\caption{\textbf{Ablation of the policy input.} Mean success (\%) $\pm$ standard error over six RoboTwin~2.0 tasks using \method{}-M. Alternative inputs replace the final decoder features; additional inputs concatenate left-view RGB (via ResNet-18), frozen DINOv2 tokens, or stereo features from wrist pairs.}
\label{tab:ablation_policy}
\setlength{\tabcolsep}{2.2pt}
\resizebox{\columnwidth}{!}{%
\begin{tabular}{@{} l c ccc ccc @{}}
\toprule
 & & \multicolumn{3}{c}{Alternative input} & \multicolumn{3}{c}{Additional input} \\
\cmidrule(lr){3-5}\cmidrule(l){6-8}
Setting & Base & Block 2 & Block 4 & Depth & + RGB & + DINOv2 & + Wrist \\
\midrule
Easy & 79.7\scriptsize{$\pm$1.6} & 78.7\scriptsize{$\pm$1.6} & 80.2\scriptsize{$\pm$1.6} & 55.8\scriptsize{$\pm$1.7} & 65.3\scriptsize{$\pm$1.9} & \textbf{81.2}\scriptsize{$\pm$1.5} & 39.0\scriptsize{$\pm$1.5} \\
Hard & \textbf{35.7}\scriptsize{$\pm$1.8} & 26.2\scriptsize{$\pm$1.6} & \textbf{35.7}\scriptsize{$\pm$1.7} & 18.5\scriptsize{$\pm$1.4} & 12.5\scriptsize{$\pm$1.3} & 11.2\scriptsize{$\pm$1.2} & 8.5\scriptsize{$\pm$0.9} \\
\bottomrule
\end{tabular}%
}
\end{table}

\subsubsection{Real-world experiments}
\myparagraph{Setup.}
We evaluate robustness under unseen backgrounds and object instances on a 7-DoF Franka arm observed by an external ZED Mini stereo camera.
The six tasks involve transparent, reflective, and small objects and require precise placement: inserting a straw into a bottle, placing a lid on a pot, pouring particles from a glass into a bowl, placing a cube on a riser, hanging a mug on a stand, and stacking a cube on a block (Fig.~\ref{fig:real}).
For each task, all methods use the same 150 teleoperated demonstrations collected in clean scenes.
Evaluation introduces unseen tablecloths and object instances, with 20 rollouts per method and task, matched initial placements across methods, and a 40\,s limit per rollout.
We report successful object lifting (\textit{Pick}) and full task completion (\textit{Task}) separately, and compare the image-based and feature-based baselines from \cref{tab:robotwin} with the same augmentation and training recipe.
More experiments and details are provided in the supplementary.

\myparagraph{Results.}
\cref{tab:real_ood} shows that additional views alone do not ensure robust real-world manipulation.
Neither the monocular RGB policy nor Stereo-DP completes a single rollout under the scene and object changes; at best they still grasp the mug in hang cup but never hang it.
In contrast, policies using pretrained visual features complete tasks, supporting the value of visual priors beyond the task demonstrations.
FoundationStereo and \method{} outperform StereoPolicy on every task, suggesting that stereo-pretrained features provide a more effective starting point than learning stereo fusion from limited demonstrations.
\method{} achieves the highest pick and task success on all six tasks.
These results support the transferability of \method{}'s frozen stereo features to robust real-world control, although precise straw insertion remains challenging.

\subsection{Ablations}
\label{sec:exp_ablation}

\myparagraph{Setup.}
\cref{tab:ablation_stereo} evaluates architectural and training variants of \method{}-M in the zero-shot setting after 50k steps, with batch size 128 and learning rate $10^{-4}$.
\cref{tab:ablation_policy} varies the policy input on the six RoboTwin~2.0 tasks, keeping the action model and training recipe fixed.

\myparagraph{Stereo model.}
Row-restricted cross-attention outperforms 2D attention
at matched parameter count, while the anchor-based
readout reduces error by 11--29\% relative to direct
regression. These results support retaining lightweight
stereo-specific guidance within the feed-forward model.
Pooling the global pass also improves every benchmark, favoring coarse global interaction alongside local attention. Among encoders, DAv2 performs best on KITTI and Middlebury, while DINOv3 \cite{simeoni2025dinov3} and DAv3~\cite{lin2025depth} achieve slightly lower ETH3D error.
DAv2 also outperforms CroCo when both use global
cross-attention, although their different capacities
prevent isolating the effect of pretraining.
Higher input resolution and replacing FSD-ZS with
SynLarge each improve all four benchmarks. SceneFlow alone does not transfer to real images, similar to WAFT-Stereo \cite{wang2026waftstereo} results.
Without matching-specific structure, correspondence has to be learned from data, so the model depends on large and diverse training sets.

\myparagraph{Policy input.}
Decoder depth affects robustness more than clean-scene
performance: block~2 performs comparably on Easy but
is weaker on Hard, whereas block~4 already matches the final output.
Thus, the policy benefits from later decoder features,
but using the final block is not essential.
Replacing features with the same model's predicted
depth lowers success in both settings, favoring
feature-based conditioning for this policy.

Additional inputs do not improve robustness under
the tested fusion scheme. DINOv2 tokens slightly improve Easy success but substantially reduce Hard success, showing that clean-scene gains can conceal weaker robustness.
RGB and wrist stereo inputs reduce success even on Easy, so their degradation is not specific to domain randomization.
More visual information therefore does not automatically yield more effective policy inputs.

%% file: sec/5_conclusion.tex
\section{Conclusion}
\label{sec:conclusion}

We presented \method{}, a stereo vision transformer that produces accurate disparity and transferable stereo features in a single forward pass.
With one checkpoint, it achieves leading accuracy across five stereo benchmarks while maintaining efficient inference.
Its predicted depth improves grasping on transparent objects, while its frozen features improve diffusion-policy robustness under unseen visual variation in both simulator and real scenes. 
Our policy study focuses on task-specific diffusion policies.
Extending \method to vision-language-action models~\cite{black2025pi05,bjorck2025groot} and
world-action models~\cite{agarwal2026cosmos} is a natural next step. Currently, \method{} processes stereo pairs independently per frame, leaving temporal consistency across video sequences as an avenue for future work.

\section*{Acknowledgement}
This work was supported by the Swiss AI Initiative through a grant from the Swiss National Supercomputing Centre (CSCS) under project ID ab036 on the Alps infrastructure; the Swiss National Science Foundation (Advanced Grant 216260: ``Beyond Frozen Worlds: Capturing Functional 3D Digital Twins from the Real World"); the European Union's Horizon Europe research and innovation programme under grant agreement No. 101214398 (ELLIOT); and the Horizon Europe programme under grant agreement No. 101298421 (GRAIL). Dingxi Zhang is also supported by the Max Planck ETH Center for Learning Systems (CLS).

%% file: sec/X_suppl.tex
\setcounter{table}{0}
\renewcommand{\thetable}{S\arabic{table}}
\setcounter{figure}{0}
\renewcommand{\thefigure}{S\arabic{figure}}
\setcounter{equation}{0}
\renewcommand{\theequation}{S\arabic{equation}}
\maketitlesupplementary

In this supplementary material, we provide additional quantitative and qualitative results and additional implementation details that complement the main paper. 

\section{Model and training details}
\label{sec:supp_details}

\myparagraph{Architecture.}
We extract features from encoder layers $\{3,6,9,12\}$ for ViT-B (\method{}-M) and $\{5,12,18,24\}$ for ViT-L (\method{}-L), concatenate them, and linearly project them to the decoder width $C$.
Both views are processed in a single batch by the shared encoder.
The decoder operates at $1/14$ input resolution.
A $952 \times 1680$ input produces $68 \times 120 = 8{,}160$ tokens per view.
At this resolution, each window pass partitions the tokens into a $4 \times 4$ grid of windows,
each containing $17 \times 30$ tokens. The global pass operates on the $2\times$ downsampled $34 \times 60$ grid, with cross-attention restricted to corresponding epipolar rows.

The disparity head comprises a $3 \times 3$ convolution, a $1 \times 1$ convolution producing 4096 channels,
and a $1 \times 1$ projection producing logits over $M=128$ disparity anchors.
A transposed convolution with kernel size and stride 14 predicts nine convex-upsampling weights
~\cite{teed2020raft} and three mixture-of-Laplace parameters at each output pixel.
The encoder is initialized from Depth Anything~V2~\cite{yang2024dav2}, and the decoder from CroCo-pretrained FreeFlow~\cite{bargatin2026freeflow}.
The feature projection and disparity head are trained from scratch.

\myparagraph{Supervision.}
Following SEA-RAFT~\cite{wang2024searaft}, we supervise the full-resolution disparity with a mixture-of-Laplace (MoL) negative log-likelihood.
At each pixel, the head predicts the disparity $\hat d$, two mixture logits, and a log-scale $\gamma$.
Softmax normalization converts the logits into mixture weights $\alpha_1$ and $\alpha_2$.
Both Laplace components are centered at $\hat d$: one has a fixed unit scale $\beta_1=1$, while the other
has scale $\beta_2=\exp(\gamma)$, with $\gamma$ clamped to $[0,10]$.
Writing $e(p)=|d_{\mathrm{gt}}(p)-\hat d(p)|$, the loss is
\begin{equation}
  \mathcal{L}_{\mathrm{MoL}}
  =
  -\frac{1}{|\Omega|}
  \sum_{p\in\Omega}
  \log\!\left[
    \sum_{i=1}^{2}
    \frac{\alpha_i(p)}{2\beta_i(p)}
    \exp\!\left(-\frac{e(p)}{\beta_i(p)}\right)
  \right],
\end{equation}
where $\Omega$ contains pixels with valid ground-truth disparity.
The learned-scale component accommodates large residuals, while the unit-scale component retains an $L_1$-like penalty. The mixture parameters are used only for training.

\myparagraph{Checkpoints.}
We will release four checkpoints: a synthetic-only and a benchmark-fine-tuned checkpoint for each of
\method{}-M and \method{}-L.
The synthetic-only checkpoints, trained on SynLarge at $952 \times 1680$, are used for zero-shot stereo
evaluation (Tab. 2) and all robotics experiments (Tab. 3-5).
The benchmark checkpoints are fine-tuned at $1456 \times 2520$ following Sec. 3.2 and used for the official results in Tab. 1.

\begin{figure}[t]
  \centering
  \includegraphics[width=\linewidth]{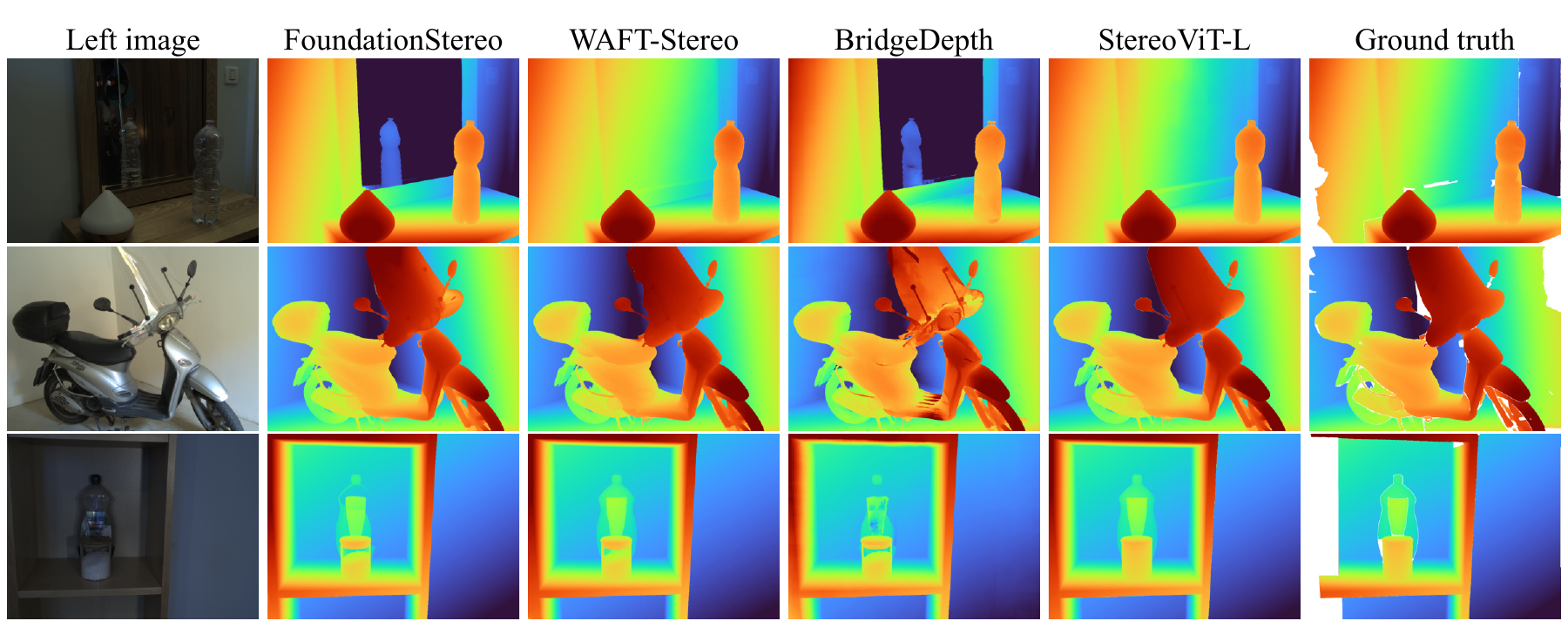}
  \caption{Qualitative zero-shot results on Booster dataset \cite{ramirez2023booster}}
  \label{fig:supp_qual_booster}
\end{figure}

\begin{table}[t]
\centering
\small
\caption{Architectural configurations and parameter counts for \method{} variants.}
\setlength{\tabcolsep}{6pt}
\begin{tabular}{@{}l cc@{}}
\toprule
\textbf{Component} & \textbf{\method{}-M} & \textbf{\method{}-L} \\
\midrule
\textbf{Encoder} & DAv2 ViT-B & DAv2 ViT-L \\
\quad Blocks / Dim & 12 / 768 & 24 / 1024 \\
\textbf{Projection} & $4 \times 768 \rightarrow 384$ & $4 \times 1024 \rightarrow 512$ \\
\textbf{Decoder} & 6 blocks, 6 heads & 8 blocks, 8 heads \\
\quad Hidden Dim & 384 & 512 \\
\midrule
\textbf{Parameters} & 175.6M & 474M \\
\bottomrule
\end{tabular}
\label{tab:arch}
\end{table}

\section{Additional stereo results}
\label{sec:supp_stereo}

\myparagraph{Evaluation metrics.}
For our local evaluations, let $\Omega_i$ denote the pixels in image $i$ with valid ground-truth disparity,
restricted to non-occluded pixels when stated. Given ground truth $d_{i,p}$ and prediction $\hat d_{i,p}$, the absolute disparity error is $e_{i,p} = |\hat d_{i,p} - d_{i,p}|$.
Over $N$ images, we compute
\begin{align}
  \mathrm{EPE}
  &= \frac{1}{N}\sum_{i=1}^{N}
     \frac{1}{|\Omega_i|}
     \sum_{p\in\Omega_i} e_{i,p}, \\
  \mathrm{BP}\text{-}x
  &= \frac{100}{N}\sum_{i=1}^{N}
     \frac{1}{|\Omega_i|}
     \sum_{p\in\Omega_i}
     \mathbf{1}[e_{i,p} > x], \\
  \mathrm{D1}
  &= 100\,
     \frac{
       \sum_{i=1}^{N}\sum_{p\in\Omega_i}
       \mathbf{1}[e_{i,p} > 3
       \,\wedge\, e_{i,p} > 0.05d_{i,p}]
     }{
       \sum_{i=1}^{N}|\Omega_i|
     }.
\end{align}
EPE is measured in pixels at the evaluation resolution; BP-$x$ and D1 are percentages.
EPE and BP-$x$ are averaged per image, whereas D1 pools valid pixels across images, following the KITTI~2015
protocol~\cite{menze2015kitti}. We apply the same D1 criterion to KITTI in the zero-shot evaluation.

\begin{table*}[ht]
\centering\small\setlength{\tabcolsep}{4pt}
\caption{\textbf{Extended zero-shot comparison.} Evaluation on the training splits using all valid
ground-truth pixels; Middlebury is evaluated at quarter resolution.
BP-$x$ and D1 are reported in \%, and EPE in pixels. Latency and peak memory are measured in FP32 on a
$544{\times}960$ input using one GH200 GPU, following Tab. 1.
Lower is better.}
\label{tab:supp_zeroshot}
\begin{tabular}{l cc cc cc cc ccc}
\toprule
\multirow{2}{*}{Method} & \multicolumn{2}{c}{ETH3D} & \multicolumn{2}{c}{Middlebury} & \multicolumn{2}{c}{KITTI 2012} & \multicolumn{2}{c}{KITTI 2015} & Params & Latency & Memory \\
\cmidrule(lr){2-3}\cmidrule(lr){4-5}\cmidrule(lr){6-7}\cmidrule(lr){8-9}
 & BP-1 & EPE & BP-2 & EPE & D1 & EPE & D1 & EPE & (M) & (ms) & (GB) \\
\midrule
\multicolumn{12}{l}{\emph{Cost volume and iterative refinement}} \\
RAFT-Stereo~\cite{lipson2021raftstereo} & 2.60 & 0.27 & 10.25 & 1.21 & 4.06 & 0.90 & 5.43 & 1.13 & 11 & 139 & 1.63 \\
IGEV \cite{xu2023igev} & 4.06 & 0.33 & 8.88 & 1.05 & 4.73 & 1.03 & 5.79 & 1.21 & 13 & 141 & 1.00 \\
Selective-IGEV~\cite{wang2024selective} & 6.07 & 1.41 & 9.29 & 1.14 & 5.18 & 1.09 & 5.79 & 1.25 & 13 & 199 & 1.00 \\
UniMatch~\cite{xu2023unimatch} & 6.24 & 0.42 & 9.71 & 1.13 & 4.91 & 1.10 & 5.77 & 1.21 & 7 & 53 & 1.56 \\
MonSter \cite{cheng2025monster} & 1.33 & 0.22 & 5.53 & 0.62 & 2.90 & 0.73 & 3.23 & 0.88 & 389 & 232 & 2.75 \\
DEFOM-Stereo \cite{jiang2025defom} & 2.37 & 0.34 & 5.52 & 0.62 & 3.43 & 0.84 & 4.77 & 1.06 & 383 & 153 & 3.23 \\
StereoAnywhere~\cite{bartolomei2025stereoanywhere} & 2.41 & 0.33 & 5.62 & 0.73 & 3.38 & 0.87 & 3.74 & 0.97 & 347 & 340 & 4.04 \\
BridgeDepth~\cite{guan2025bridgedepth} & 1.25 & 0.23 & 4.30 & 0.62 & 3.33 & 0.83 & 4.52 & 1.08 & 346 & 97 & 1.89 \\
FoundationStereo~\cite{wen2025foundationstereo} & 0.65 & 0.17 & 2.58 & 0.49 & \textbf{2.52} & \textbf{0.67} & \textbf{2.83} & \textbf{0.86} & 375 & 469 & 4.68 \\
Fast-FoundationStereo~\cite{wen2026fastfoundationstereo} & 1.75 & 0.25 & 4.42 & 0.75 & 2.68 & 0.70 & 3.40 & 0.92 & 18 & 85 & 3.15 \\
S2M2-XL~\cite{min2025s2m2} & 0.58 & 0.19 & 2.74 & 0.43 & 4.06 & 0.85 & 3.09 & 0.89 & 406 & 160 & 3.56 \\
\multicolumn{12}{l}{\emph{Attention or warping without iterative cost filtering}} \\

WAFT-Stereo-L~\cite{wang2026waftstereo} & 0.53 & 0.15 & 2.22 & 0.42 & 2.83 & 0.73 & 3.08 & 0.90 & 380 & 150 & 2.83 \\
DispViT+~\cite{guan2026dispvit} & 0.57 & 0.15 & 3.31 & 0.52 & 2.93 & 0.73 & 3.09 & 0.89 & 1282 & 134 & 6.25 \\
\midrule
\method-M & 0.54 & 0.14 & 2.05 & 0.36 & 2.57 & 0.71 & 2.97 & 0.89 & 176 & \textbf{41} & \textbf{0.96} \\
\method-L & \textbf{0.48} & \textbf{0.13} & \textbf{1.82} & \textbf{0.33} & 2.61 & 0.71 & 3.23 & 0.94 & 474 & 97 & 2.16 \\
\bottomrule
\end{tabular}
\end{table*}

\myparagraph{Extended zero-shot comparison.}
\cref{tab:supp_zeroshot} extends Tab.2 with additional stereo models.
We use released baseline checkpoints and their official inference implementations, with a shared evaluation
pipeline for ground-truth loading, validity masks, and metric aggregation.
Efficiency is measured using the FP32 protocol of Tab. 1.
\method{}-L retains the lowest errors on ETH3D and Middlebury, while \method{}-M has the lowest latency and peak memory among the compared methods.
NBS~\cite{taamazyan2026nbs} is excluded because its weights are not released; Tab. 1 reports the latency of our re-implementation.

\begin{figure*}[t]
\centering
\includegraphics[width=\linewidth]{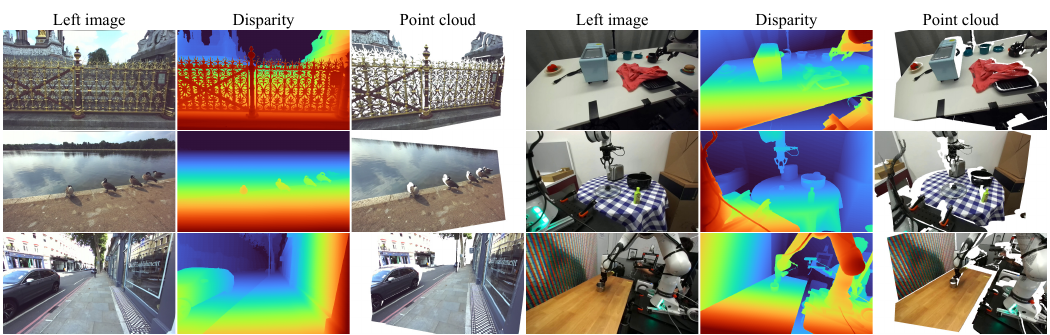}
\caption{\textbf{In the wild results.}
SouthKensington SV~\cite{skstereo} (left) and DROID~\cite{khazatsky2024droid} (right).
Each example shows the left image, predicted disparity, and reconstructed point cloud rendered from a novel viewpoint.}
\label{fig:supp_inthewild}
\end{figure*}

\begin{figure*}[t]\centering
\includegraphics[width=\linewidth]{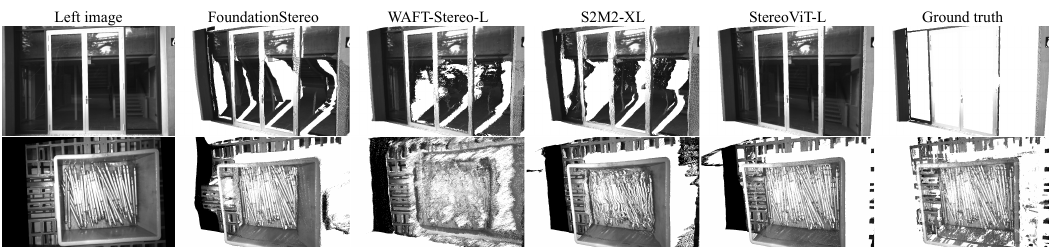}
\caption{\textbf{Zero-shot point clouds on ETH3D and XYZ-IBD}. All methods are back-projected with the dataset calibration and shown from the same novel viewpoint.}
\label{fig:supp_cmp_cloud}\end{figure*}

\myparagraph{Additional qualitative results.}
\cref{fig:supp_qual_booster} compares predictions on Booster scenes with transparent and specular surfaces~\cite{ramirez2023booster}.
We further apply \method{}-L zero-shot to SouthKensington SV~\cite{skstereo} and
DROID~\cite{khazatsky2024droid}, covering indoor/outdoor scenes and robot manipulation settings, respectively
(\cref{fig:supp_inthewild}). Fig.~\ref{fig:supp_cmp_cloud} compares back-projected point clouds on ETH3D \cite{schops2017eth3d} and XYZ-IBD \cite{huang2025xyzibd}. On the glass doors, FoundationStereo, WAFT-Stereo-L and S2M2-XL see through the glass and leave large holes, whereas \method-L reconstructs the doors as planar surfaces. In the XYZ-IBD bins of reflective metal parts, WAFT-Stereo-L and S2M2-XL degrade into a smeared surface, while \method-L preserves the individual rods and flanges.
The predicted depth is back-projected using the camera calibration, with only points at depth discontinuities removed.
The examples show coherent reconstructions of thin and repetitive structures, distant objects, and challenging surfaces such as glass and cloth.

\myparagraph{Efficiency in bfloat16.}
\cref{tab:supp_eff} complements the FP32 comparison with bfloat16 inference, using the same zero-shot
checkpoints and re-evaluating accuracy in this precision.
\method{}-M achieves the lowest latency and peak memory, while \method{}-L obtains the lowest ETH3D BP-0.5 among the evaluated methods.
At similar counted FLOPs, \method{}-M runs $3.3\times$ faster than the real time stereo approach Fast-FoundationStereo, and \method{}-L runs $3.2\times$ faster than WAFT-Stereo-L.
For both \method{} variants, switching from FP32 to bfloat16 changes the metrics in Tab. 1 by at most 0.01\,px for EPE and 0.01 percentage points for error rates.

\begin{table}[t]
\centering
\scriptsize
\setlength{\tabcolsep}{1.5pt}
\caption{\textbf{Runtime and memory efficiency in \texttt{bfloat16}.} Latency and peak GPU memory are measured on a $544{\times}960$ input using a single GH200 GPU. FLOPs are counted via \texttt{torch.utils.flop\_counter}. Accuracy is evaluated on the ETH3D training split over all valid pixels.}
\label{tab:supp_eff}
\begin{tabular*}{\columnwidth}{@{\extracolsep{\fill}}l rrrrr@{}}
\toprule
& \multicolumn{1}{c}{Params} & \multicolumn{1}{c}{TFLOPs} & \multicolumn{1}{c}{Latency} & \multicolumn{1}{c}{Mem.} & \multicolumn{1}{c}{BP-0.5} \\
Method & \multicolumn{1}{c}{(M)} & \multicolumn{1}{c}{($\downarrow$)} & \multicolumn{1}{c}{(ms $\downarrow$)} & \multicolumn{1}{c}{(GB $\downarrow$)} & \multicolumn{1}{c}{(\% $\downarrow$)} \\
\midrule
FoundationStereo \cite{wen2025foundationstereo}           & 375 & 27.50 & 361 & 3.70 & 2.96 \\
Fast-FoundationStereo \cite{wen2026fastfoundationstereo} & 18  & \textbf{1.80} & 119 & 8.80 & 5.78 \\
S2M2-XL \cite{min2025s2m2}                               & 406 & 12.93 & 153 & 2.78 & 4.05 \\
BridgeDepth \cite{guan2025bridgedepth}                   & 346 & 2.68  & 94  & 1.71 & 5.31 \\
WAFT-Stereo-L \cite{wang2026waftstereo}                  & 380 & 5.83  & 142 & 2.84 & 2.00 \\
\midrule
\method-M                                                & 176 & \underline{1.95} & \textbf{36} & \textbf{0.53} & \underline{1.74} \\
\method-L                                                & 474 & 5.81  & \underline{45} & \underline{1.11} & \textbf{1.48} \\
\bottomrule
\end{tabular*}
\end{table}

\myparagraph{Official leaderboards.}
Fig.~\ref{fig:supp_leaderboards} shows the public leaderboards at submission time, where \method\ ranks first on KITTI 2012 and 2015, ETH3D (BP-2), Middlebury (BP-4) and Spring. All metrics remain available on the benchmark websites.

\begin{figure*}[t]
\centering
\includegraphics[width=\textwidth]{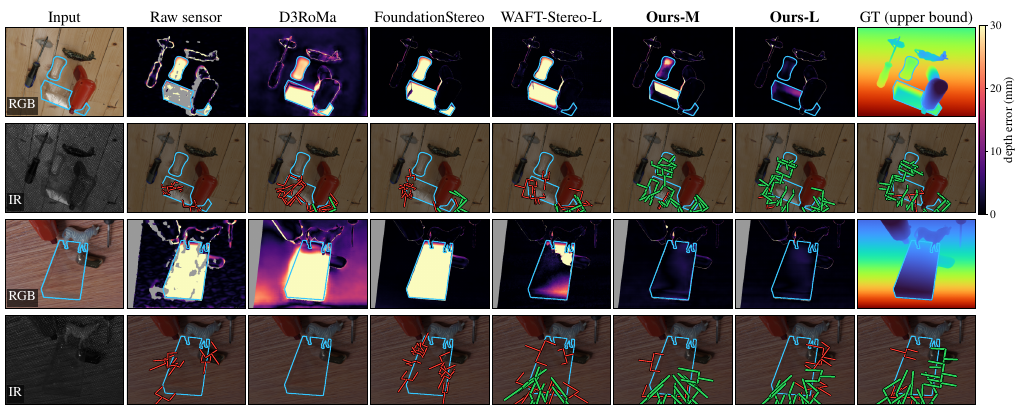}
\caption{\textbf{Additional qualitative depth and grasping results on DREDS-CatNovel.}}
\label{fig:supp_dreds_qual}
\end{figure*}

\section{Grasping on DREDS}
\label{sec:supp_dreds}

\myparagraph{Protocol.}
We evaluate on DREDS-CatNovel~\cite{dai2022dreds}, using eight views from each of 45 scene layouts
derived from GraspNet-1Billion~\cite{fang2023graspnet}, for a total of 360 stereo observations.
Object materials are randomized across observations among diffuse, specular, and transparent categories.
Each observation includes a simulated RealSense D415 active-IR stereo pair ($1280 \times 720$, 55\,mm baseline), simulated sensor depth, ground-truth depth, instance masks, and object material labels.
Object meshes and poses are obtained from the GraspNet-1Billion annotations.

All stereo methods receive the same IR images. Baselines use their released checkpoints and default
inference settings, while \method{} uses the SynLarge-trained checkpoints described in Sec. 3.2.
D3RoMa~\cite{wei2024d3roma} uses a checkpoint trained on DREDS; the remaining stereo methods receive
no DREDS-specific training. We compute depth RMSE and $\delta_{1.05}$ at $640 \times 360$, restricting evaluation to pixels with ground-truth depth in $[0.2,2]$\,m.
Metrics are reported over all valid pixels and separately over object pixels of each material class.

Each depth map is back-projected using the DREDS camera intrinsics and cropped to the workspace
with the official GraspNet test-time mask. The resulting point cloud is passed to a fixed
pretrained EconomicGrasp~\cite{wu2024economic} or GSNet~\cite{wang2021gsnet} detector.
We evaluate predicted grasps using the GraspNet-1Billion protocol: non-maximum suppression,
collision checking against the ground-truth objects and table, and force-closure evaluation.
AP averages Precision@$k$ over $k=1,\ldots,50$ and friction coefficients $\mu \in \{0.2,0.4,0.6,0.8,1.0,1.2\}$.
For each material class, AP is computed using grasps assigned to objects of that class and averaged over
views containing at least one such object. A view containing the material but no predicted grasp for that class contributes zero.

For simulated grasp success rate (SR), we retain grasps whose approach direction lies within $30^\circ$ of vertical, following D3RoMa~\cite{wei2024d3roma}.
We additionally reject grasps that cause the Franka hand to collide with the perceived point
cloud of other objects, accounting for differences between the Franka hand and GraspNet's gripper model.
The highest-confidence remaining grasp is executed in MuJoCo~\cite{mujoco} using a floating Franka hand.
After closing, the hand is lifted by 15\,cm; a trial succeeds if the object rises by at least
10\,cm and remains held. We report the standard deviation of SR over 10{,}000 bootstrap resamples of the 45 scenes, retaining all eight views of each sampled scene.

\myparagraph{Per-material results.}
\cref{tab:supp_dreds_material} shows that the zero-shot stereo methods achieve similar depth accuracy and grasp AP on specular and diffuse objects.
Larger differences emerge on transparent objects, where \method{}-L reduces RMSE by 23\% and improves
$\delta_{1.05}$ by 9.5 percentage points relative to WAFT-Stereo-L, the strongest baseline on both
depth metrics. These gains are accompanied by the highest transparent-object grasp AP.
The material breakdown therefore reveals a benefit on challenging surfaces that is less apparent
in the aggregate AP reported in Tab. 3.
Additional qualitative results are provided in \cref{fig:supp_dreds_qual}.

\myparagraph{Second grasp detector.}
With GSNet \cite{wang2021gsnet}, \method{}-L again achieves the highest AP and AP$_\mathrm{T}$ among the evaluated stereo methods (\cref{tab:dreds_gsnet}), extending the grasp-precision gains observed with EconomicGrasp \cite{wu2024economic} to a second detector. \method{}-M attains the highest observed SR.
The different rankings highlight that analytic precision over a ranked grasp set and the success
of a single executed grasp measure complementary aspects of downstream performance.

\begin{table*}[t]
\centering
\caption{\textbf{Depth accuracy and grasp AP by material
on DREDS-CatNovel.} Depth metrics are evaluated on object pixels of each
material class; grasp AP uses EconomicGrasp. RMSE is reported in mm and $\delta_{1.05}$ in \%.
$^\dagger$: trained on DREDS; other stereo methods are evaluated without DREDS-specific training.}
\label{tab:supp_dreds_material}
\setlength{\tabcolsep}{4pt}
\begin{tabular}{l|ccc|ccc|ccc}
\toprule
 & \multicolumn{3}{c|}{Transparent} & \multicolumn{3}{c|}{Specular} & \multicolumn{3}{c}{Diffuse} \\
Depth source & RMSE$\downarrow$ & $\delta_{1.05}\!\uparrow$ & AP$\uparrow$
 & RMSE$\downarrow$ & $\delta_{1.05}\!\uparrow$ & AP$\uparrow$
 & RMSE$\downarrow$ & $\delta_{1.05}\!\uparrow$ & AP$\uparrow$ \\
\midrule
Raw sensor (sim.\ D415) & 75.9 & 37.2 & 3.1 & 40.5 & 90.6 & 23.3 & 36.6 & 93.3 & 26.0 \\
D3RoMa$^\dagger$ & 45.5 & 53.2 & 10.3 & 14.8 & 93.3 & 24.2 & 14.0 & 94.7 & 26.9 \\
FoundationStereo & 59.4 & 46.8 & 10.0 & 7.1 & 98.8 & 29.7 & 6.4 & 99.1 & 30.7 \\
WAFT-Stereo-L & 44.2 & 56.9 & 14.7 & 7.5 & 98.9 & 29.8 & 7.4 & 98.9 & 30.3 \\
\method{}-M & 47.0 & 52.8 & 13.8 & 7.5 & 98.8 & 30.2 & 7.1 & 98.8 & 30.5 \\
\method{}-L & 34.0 & 66.4 & 16.0 & 7.1 & 98.9 & 30.0 & 6.7 & 98.9 & 30.7 \\
\midrule
\textit{GT depth} & -- & -- & \textit{27.9} & -- & -- & \textit{29.4} & -- & -- & \textit{29.8} \\
\bottomrule
\end{tabular}\\[2pt]
\end{table*}

\begin{table}[t]
\centering
\caption{\textbf{Grasping with GSNet on DREDS-CatNovel.} We use the same depth predictions and evaluation
protocol as in Tab. 3. AP$_\mathrm{T}$ evaluates transparent objects; SR subscripts report bootstrap standard deviations. $^\dagger$: trained on DREDS.}
\label{tab:dreds_gsnet}
\setlength{\tabcolsep}{4pt}
\begin{tabular}{lccc}
\toprule
Depth source & AP$\uparrow$ & AP$_\mathrm{T}$$\uparrow$ & SR (\%)$\uparrow$ \\
\midrule
Raw sensor (sim.\ D415) & 19.3 & 2.0 & 44.7$_{\pm3.1}$ \\
D3RoMa$^\dagger$ & 20.5 & 5.6 & 43.3$_{\pm3.1}$ \\
FoundationStereo & 23.7 & 6.0 & 51.7$_{\pm3.3}$ \\
WAFT-Stereo-L & 24.6 & 8.5 & 50.6$_{\pm3.7}$ \\
\method{}-M & 24.7 & 8.5 & \textbf{56.7}$_{\pm3.4}$ \\
\method{}-L & \textbf{25.0} & \textbf{9.2} & 53.6$_{\pm3.4}$ \\
\midrule
\textit{GT depth} & \textit{26.8} & \textit{15.2} & \textit{55.0}$_{\pm3.6}$ \\
\bottomrule
\end{tabular}
\end{table}

\begin{table*}[t]
\centering
\footnotesize
\setlength{\tabcolsep}{6pt}
\caption{\textbf{Diffusion Policy architecture and training configuration} for simulation (RoboTwin 2.0) and real-world robot experiments.}
\label{tab:supp_dp}
\begin{tabular}{@{}l cc@{}}
\toprule
\textbf{Configuration} & \textbf{RoboTwin 2.0} & \textbf{Real Robot} \\
\midrule
Pooled feature grid & $15{\times}20$ & $18{\times}32$ \\
U-Net channels & $[256, 512, 1024]$ & $[512, 1024, 2048]$ \\
\midrule
Horizons (obs / pred / exec) & $3 / 8 / 6$ & $2 / 16 / 8$ \\
Robot & Dual-arm ALOHA-AgileX ($2{\times}6$-DoF + gripper) & 7-DoF Franka arm + Robotiq 2F-85 gripper \\
Stereo camera & Head stereo camera, $240{\times}320$ & ZED Mini (6.3\,cm baseline), $1080{\times}1920$, 10\,Hz \\
Proprioception & 14D: $2\text{ arms} \times (6\text{ joints} + \text{gripper})$ & 8D: 7 arm joints + gripper \\
Action space & 14D joint targets: $2\text{ arms} \times (6\text{ joints} + \text{gripper})$ & 10D EE target: pos.\ (3D) + 6D rot.\ + gripper \\
\midrule
Image augmentation & None & Random 90\% crop \\
Diffusion steps (train / inference) & 100 DDPM / 100 DDPM & 100 DDPM / 16 DDIM \\
Demonstrations per task & 50 & 150 \\
Optimizer & \multicolumn{2}{c}{AdamW ($\text{lr}=10^{-4}$), cosine schedule, batch size 128, 600 epochs, EMA} \\
\bottomrule
\end{tabular}
\end{table*}

\begin{figure}[t]
\centering
\includegraphics[width=\linewidth]{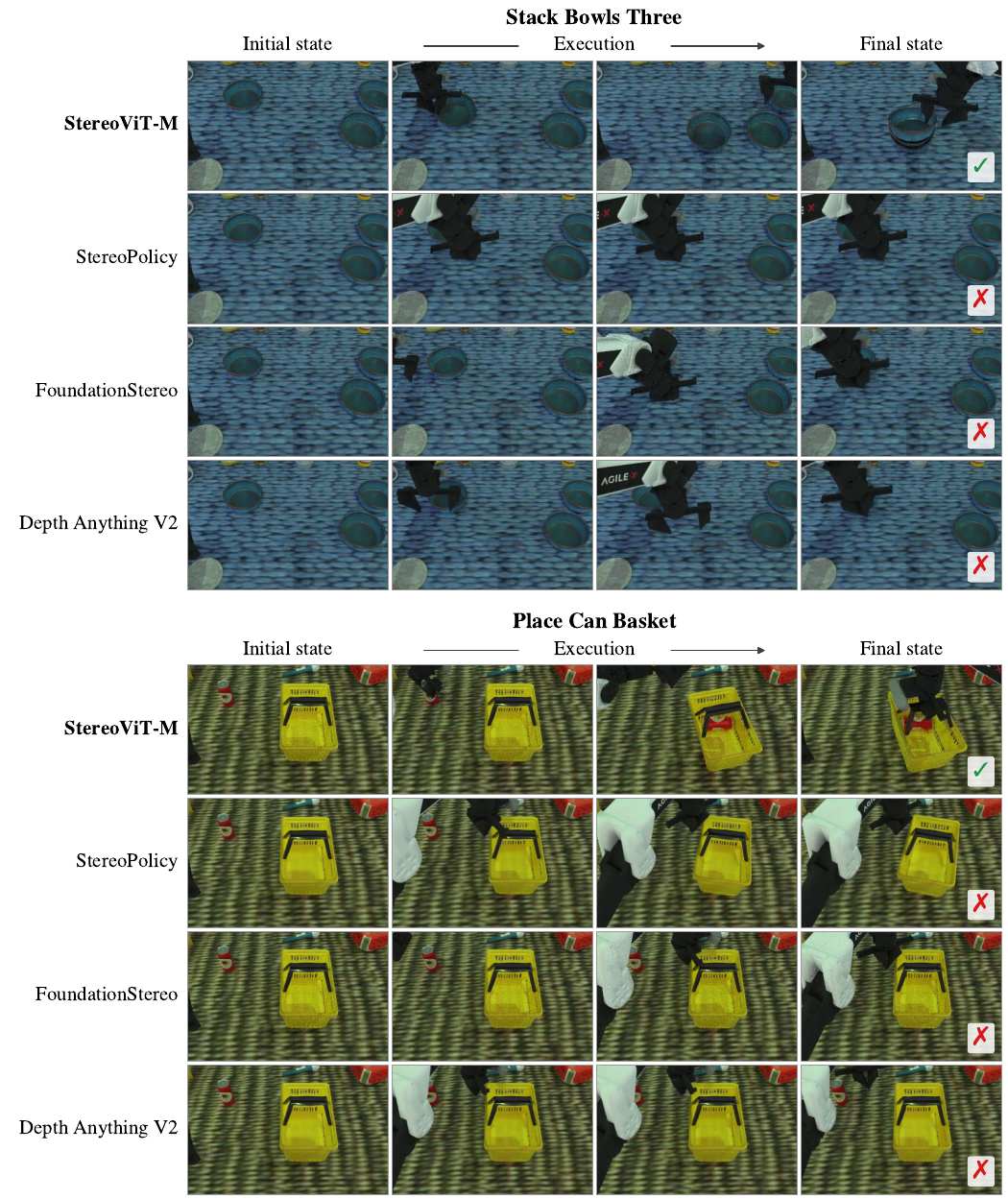}
\caption{\textbf{Qualitative comparison in domain-randomized scenes}. For each task, all policies are evaluated on the same episode (identical scene seed, object placement, clutter, textures and lighting). Columns show the initial state, two intermediate frames taken at the same time steps for every policy, and each policy's final state (task completed or step limit reached); \ding{51}/\ding{55} mark each episode's outcome.}
\label{fig:qual_hardest}
\end{figure}

\begin{table}[t]
\centering
\scriptsize
\setlength{\tabcolsep}{2.5pt}
\caption{\textbf{RoboTwin~2.0 success rates across three training seeds} (\%, 6-task average per run, and mean $\pm$ std across runs). Each run is evaluated on the same 100 episodes per task and setting on a single machine.}
\label{tab:supp_trainseeds}
\resizebox{\columnwidth}{!}{%
\begin{tabular}{@{}l ccc c ccc c@{}}
\toprule
& \multicolumn{4}{c}{\textbf{Easy}} & \multicolumn{4}{c}{\textbf{Hard}} \\
\cmidrule(lr){2-5}\cmidrule(l){6-9}
\textbf{Method} & S0 & S1 & S2 & Mean & S0 & S1 & S2 & Mean \\
\midrule
StereoPolicy \cite{han2026stereopolicy}       & 77.8 & 77.2 & 80.0 & 78.3\scriptsize{$\pm$1.5} & 20.7 & 20.5 & 22.3 & 21.2\scriptsize{$\pm$1.0} \\
DAv2-B \cite{yang2024dav2}& 78.0 & 73.3 & 76.8 & 76.0\scriptsize{$\pm$2.4} & 19.5 & 17.7 & 21.2 & 19.4\scriptsize{$\pm$1.8} \\
\method-M           & 79.7 & 77.7 & 77.8 & \textbf{78.4}\scriptsize{$\pm$1.1} & 35.7 & 36.7 & 37.2 & \textbf{36.5}\scriptsize{$\pm$0.8} \\
\bottomrule
\end{tabular}%
}
\end{table}

\begin{figure}
    \centering
    \includegraphics[width=\linewidth]{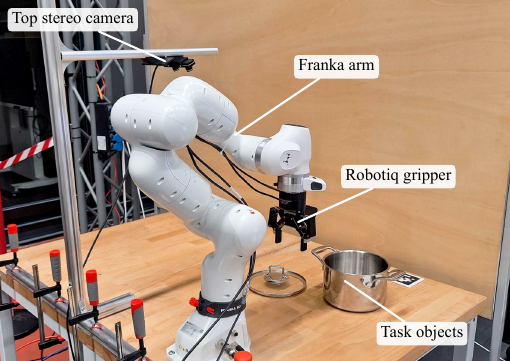}
    \caption{Real world robot arm setup.}
    \label{fig:real_setup}
\end{figure}

\begin{figure}
    \centering
    \includegraphics[width=\linewidth]{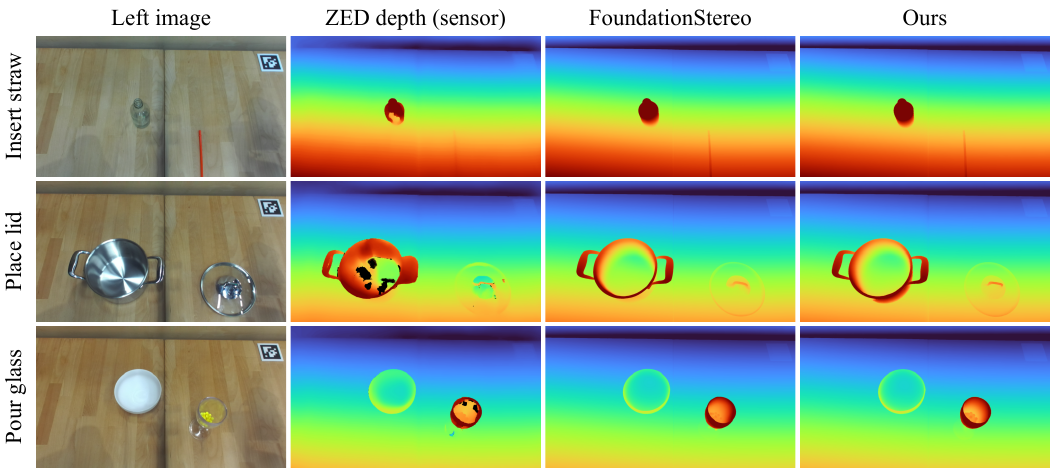}
    \caption{Depth on the real robot. The ZED sensor’s depth has holes on metal and glass. FoundationStereo and our model recover these surfaces; ours also recovers the transparent pot lid and the beads inside the glass.}
    \label{fig:real_depth}
\end{figure}

\section{Policy Learning Details}
\label{sec:supp_policy}

\myparagraph{Evaluation protocol.}
The six RoboTwin~2.0 tasks span object transfer, placement, stacking, and button pressing under a common stereo observation protocol, including Place Cans Plasticbox, Place Burger Fries, Stack Bowls Three, Click Alarmclock, Place Can Basket,
Move Can Pot.
Every method observes the same head-mounted stereo pair and is trained on the same
50 demonstrations per task, collected in clean scenes. We evaluate in clean scenes (\emph{Easy}) and in
domain-randomized scenes with cluttered tables, random textures, and varied lighting (\emph{Hard}),
which are never seen during training. For each task and setting, every policy is evaluated on the same
100 episodes: the first 100 scene seeds that the scripted expert solves, which fixes the initial object
placement, clutter, and appearance across methods. Each episode runs in its own simulator instance
with its own policy server.

\myparagraph{Feature adapter.}
Features are average-pooled to the spatial grids in \cref{tab:supp_dp}.
The adapter applies per-token LayerNorm, a $1{\times}1$ convolution to 128 channels with GroupNorm
and ReLU, three residual blocks with $3{\times}3$ convolutions and stride-2 downsampling, global average
pooling, and an MLP ($128 \rightarrow 128 \rightarrow 512$).
\cref{tab:supp_dp} summarizes the policy and training configurations. Both settings follow the respective official Diffusion Policy recipe. 

\myparagraph{Baseline implementations.}
Our StereoPolicy~\cite{han2026stereopolicy} reimplementation combines a trainable ResNet-18 with
FPN, frozen DINOv2 ViT-S/14 \cite{oquab2023dinov2} features, and a two-layer stereo transformer with 2D RoPE, producing a 128-dimensional stereo feature.
For frozen-feature baselines, we extract FoundationStereo's filtered cost volume following
StereoVLA~\cite{deng2026stereovla, han2026stereopolicy}, VGGT's final layer aggregation features following \cite{ni2026vo}, and DAv2-B's four DPT-head features.
These features use the same spatial pooling and adapter architecture, with the input projection
adjusted to their channel dimension. DP3~\cite{ze2024dp3} follows its official recipe with
1,024 farthest-point-sampled points.

\myparagraph{Variation across training seeds.}
To assess the consistency of policy performance across
training runs, we train three policies per task for \method{}-M and the two baselines closest to it in Tab. 4. Each run has independent training seeds (0, 1, 2), and keeps the demonstrations, training configuration, and pretrained visual backbones fixed in \cref{tab:supp_trainseeds}.
Each policy is evaluated on the same 100 episodes per task and setting as above, so all training runs and methods share scene seeds. We average success over the six tasks for each training run and report the mean and standard deviation over the three runs.

\section{Real-World Experiments}
\label{sec:supp_real}

\paragraph{Setup.}
A 7-DoF Franka arm with a
Robotiq 2F-85 parallel-jaw gripper is observed by a ZED Mini stereo camera (6.3\,cm baseline) mounted above the workspace and recorded at 10\,Hz.
The policy receives the rectified left/right pair.
Demonstrations are collected by teleoperation in clean scenes. Evaluation uses unseen tablecloths and object instances (Fig.~5). The real-robot policies use Diffusion Policy's real-robot horizons and augmentation (Tab.~\ref{tab:supp_dp}).

\paragraph{Tasks.}
The six tasks of Tab.~\ref{tab:real_ood} and Fig.~\ref{fig:real} are: \emph{insert straw} (pick up a straw and insert it into a glass bottle), \emph{place lid} (place a glass lid on a pot), \emph{pour glass} (pick up a wine glass and pour its particles into a bowl), \emph{place riser}, \emph{hang cup}, and \emph{stack cube}. In \emph{place riser}, the robot picks up a 45\,mm cube and places it on the top plate of a riser; risers range from 13 to 105\,mm in height, with top plates of 100--140\,mm. In \emph{stack cube}, it stacks a 40 or 50\,mm cube on a tower of one to three blocks, 25 to 105\,mm high. Both tasks require judging the target's height: the 20 evaluation configurations form pairs that place the target at the same location but at two different heights, so that the two configurations look nearly identical in the image, and each task includes a height held out from the demonstrations (55\,mm risers, 80\,mm towers). In \emph{hang cup}, the robot grasps a mug and hangs it on a mug stand; the positions of both and the direction of the mug's handle vary across configurations.

\paragraph{Data collection and evaluation.}
Each task has 150 teleoperated demonstrations, all recorded on the wooden training table with the objects placed at a different position and orientation in every demonstration. An AprilTag at the edge of the table serves to ground the table plane in the image and draw random object positions and orientations during data collection, ensuring a roughly equal distribution over the workspace. The object position and orientation to use for the next demonstration are shown to the operator on a nearby screen. We evaluate in unseen scenes: the wooden table is covered with a tablecloth never seen in training, and most tasks also swap or recolour objects. For \emph{insert straw}, we use a blue reflective tablecloth and a green instead of a red straw; for \emph{place lid}, a white tablecloth and a long-handled pan instead of the two-handled pot; for \emph{pour glass}, a red and green checkered tablecloth and a purple bowl instead of the white bowl. For the three additional tasks, we change the evaluation setup as follows: for \emph{place riser}, a white star-patterned tablecloth is used with the same cube and riser colors and shapes as in the training data, but adding more riser heights; for \emph{hang cup}, a
green tablecloth and a green instead of a blue mug; for \emph{stack cube}, a red tablecloth with a green cube and a white block instead of the blue cube and yellow block used in demonstrations. Per task we fix 20 initial object placements, and
rollout $i$ starts from the same placement for every method. Consistency of the rollout starting placements is similarly ensured using the AprilTag. A rollout ends after 40\,s or when the task is completed or aborted for hardware safety reasons, and counts as a success only if the whole task is completed.

\begin{figure*}[p]
\centering\setlength{\tabcolsep}{0pt}
\newcommand{\lb}[2]{\begin{minipage}{\textwidth}\centering\small\textbf{#1}\\[1pt]\includegraphics[width=\textwidth]{#2}\end{minipage}\\[2pt]}
\lb{Middlebury v3 (sorted by bad 4.0, all pixels)}{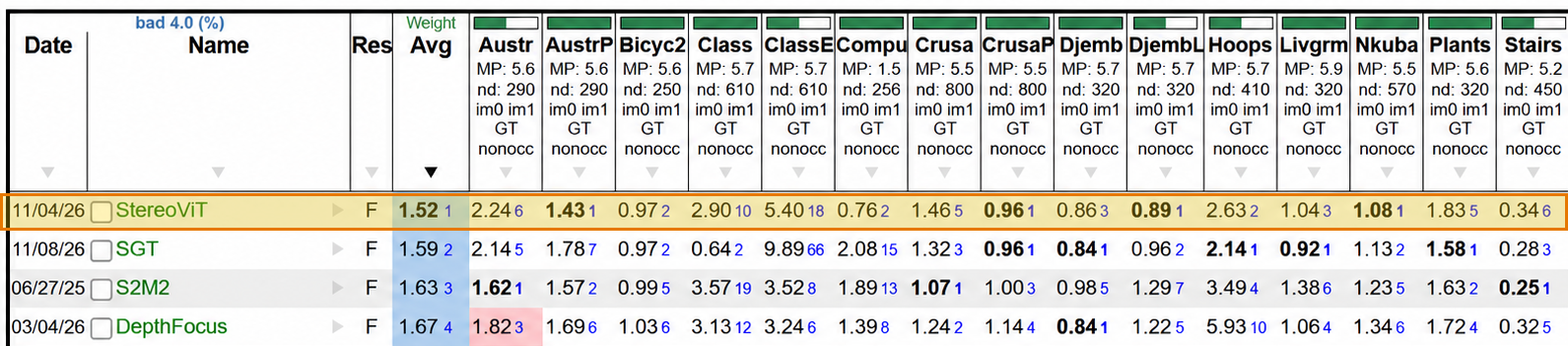}
\lb{Spring (sorted by 1px total)}{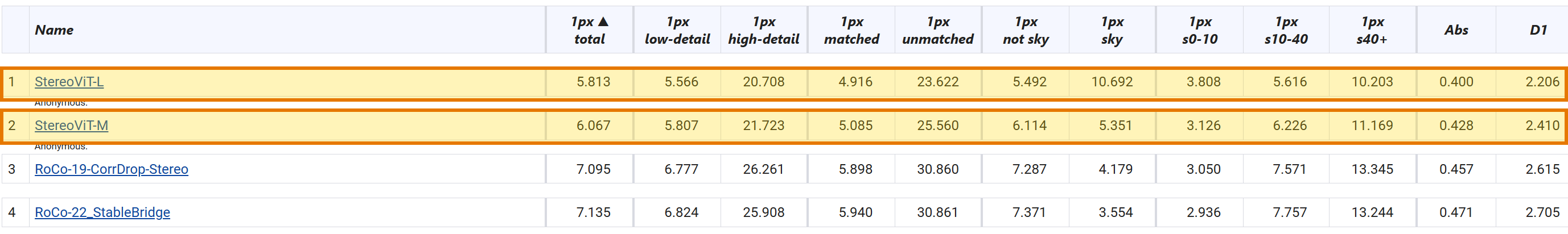}
\lb{KITTI 2015 (sorted by D1-all)}{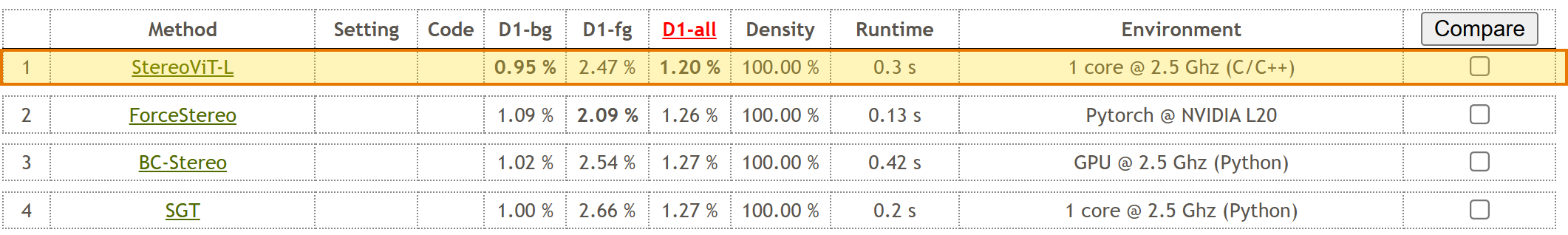}
\lb{KITTI 2012 (sorted by Out-Noc, 3\,px)}{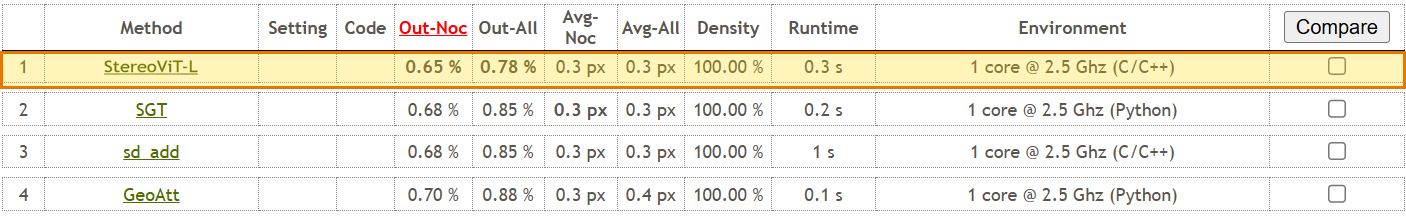}
\lb{ETH3D low-res two-view (test set, all pixels, sorted by bad 2.0)}{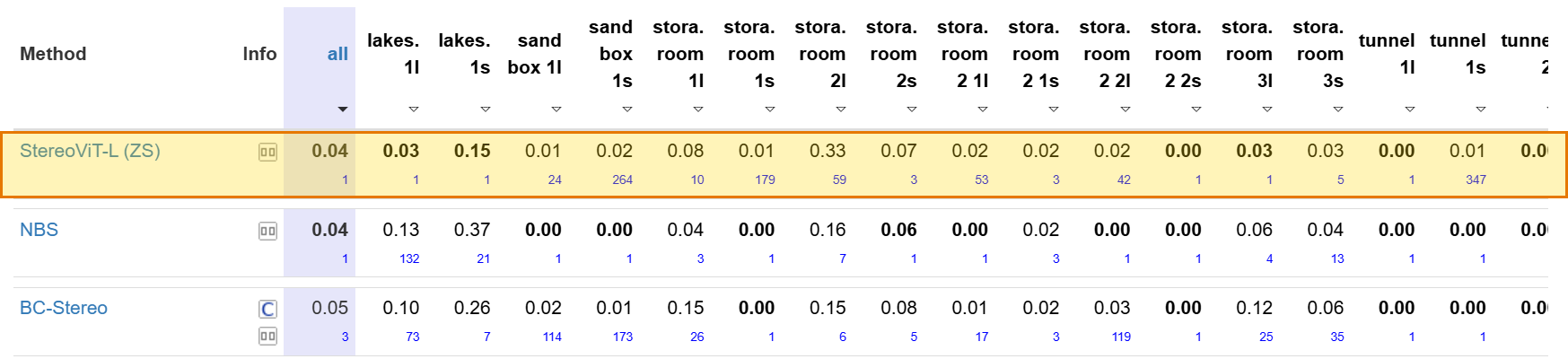}
\caption{\textbf{Official leaderboards} screenshots; our anonymous entries are highlighted. All other metrics remain available on the benchmark websites. StereoViT-L is the single fine-tuned checkpoint of Sec.~3.2; its ETH3D entry is zero-shot.}
\label{fig:supp_leaderboards}
\end{figure*}